\pdfoutput=1
\documentclass[pdflatex,iicol,sn-basic]{sn-jnl}
\usepackage{booktabs}
\usepackage{needspace}
\usepackage{amsmath,amssymb,amsfonts,mathrsfs}
\usepackage{xcolor}
\usepackage{multirow}
\newcommand{\thead}[1]{\multicolumn{1}{c}{#1}}
\usepackage{algorithm}
\usepackage{algorithmicx}
\usepackage{algpseudocode}
\theoremstyle{thmstyleone}
\newtheorem{theorem}{Theorem}
\newtheorem{proposition}{Proposition}
\newcommand{\runin}[1]{\par\noindent\textbf{#1}\ }
\newcommand{\method}{TRecQ-DM}
\providecommand{\burl}[1]{\begingroup\urlstyle{sf}\url{#1}\endgroup}
\begin{document}

\title[TRecQ-DM]{Beyond Local Reconstruction: Transition Reconstruction for Quantizing Diffusion Models}
\author[1]{\fnm{Zhouyi} \sur{Qian}}\email{24b912022@stu.hit.edu.cn}
\author[1]{\fnm{Dazhi} \sur{Zhang}}\email{zhangdazhi@hit.edu.cn}
\author[1]{\fnm{Junqi} \sur{Gao}}\email{gjunqi97@gmail.com}
\author[1]{\fnm{Yuanxun} \sur{Xu}}\email{yuanxunxu88@gmail.com}
\author[1]{\fnm{Yao} \sur{Li}}\email{yaoli0508@hit.edu.cn}
\author*[1]{\fnm{Zhichang} \sur{Guo}}\email{mathgzc@hit.edu.cn}

\affil*[1]{\orgdiv{School of Mathematics},
\orgname{Harbin Institute of Technology},
\orgaddress{\city{Harbin}, \postcode{150001}, \country{China}}}

\abstract{Post-training quantization (PTQ) of diffusion models typically reconstructs individual layers or blocks using intermediate features as local reconstruction targets. At inference, all quantized operators participate in every reverse step, so local quantization errors propagate through subsequent computation and may be amplified across quantization sites. To address this limitation, we propose \textbf{T}ransition \textbf{R}econstruction for \textbf{Q}uantizing \textbf{D}iffusion \textbf{M}odels (\method{}), a PTQ framework that directly reconstructs the model-native reverse transition. \method{} comprises \textbf{D}enoising \textbf{T}ransition \textbf{R}econstruction (DTR) and \textbf{T}ransition-Guided \textbf{Q}uantization \textbf{S}olver (TQS). DTR aligns full-precision and quantized next states under identical current states, conditions, timesteps, and sampling innovations. Under this objective, TQS initializes equivalent channel scales and jointly optimizes them with per-weight rounding, weight scales, and timestep-conditioned activation grids. We evaluate \method{} on six U-Net and DiT backbones across natural-image and remote-sensing super-resolution benchmarks. Under 4-bit weight and activation quantization, \method{} achieves the best PSNR, SSIM, and LPIPS among compared baselines on all six backbones. In calibration efficiency comparisons, it achieves both the shortest calibration time, up to $3.75\times$ faster than the fastest baseline, and the lowest peak memory. Under native INT4 deployment, \method{} provides $2.91$--$4.55\times$ denoiser speedup and $6.19$--$6.48\times$ denoiser storage compression. Furthermore, we demonstrate its generalization to text-to-image generation on Stable Diffusion v1.4.}
\maketitle
\section{Introduction}
\label{sec:introduction}
\begin{figure*}[t]
\centering
\includegraphics[width=0.95\textwidth]{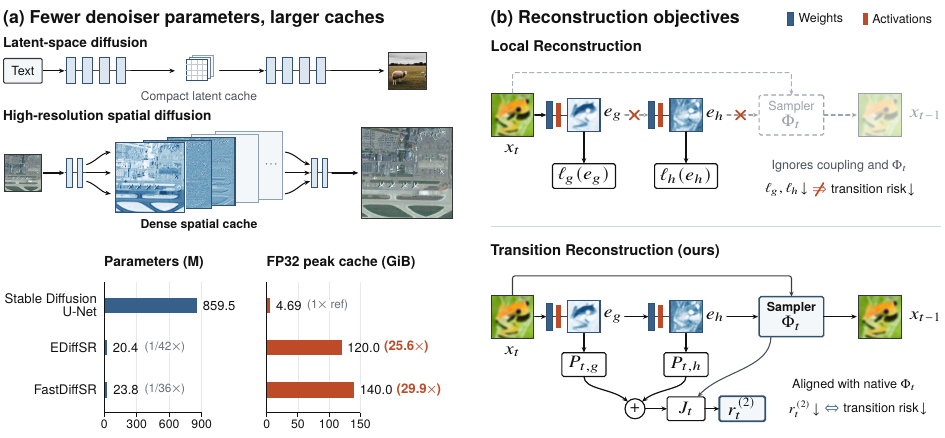}
\caption{Two challenges of local-reconstruction PTQ in high-resolution diffusion models. (a) Intermediate feature caching and representative QDrop FP32 peak cache allocation versus denoiser parameters across three backbones, showing how heavy spatial cache pressure complicates local-reconstruction quantization on high-resolution models. (b) Local reconstruction supervises units independently, ignoring interactions across units and the sampler, while transition reconstruction aligns supervision with the native reverse update}
\label{fig:motivation_objective_cache}
\end{figure*}
Post-training quantization (PTQ) reduces the storage and computational costs of weights and activations without retraining~\citep{nagel2019dfq}, making it an important compression pathway for deploying diffusion models~\citep{ho2020ddpm,song2021ddim,peebles2023dit}. Unlike networks evaluated with a single forward pass, diffusion models repeatedly invoke a shared denoiser at inference and use a prescribed sampler to map each denoiser prediction to the next state. We refer to the state update performed by the model's inference sampler as its native reverse transition. Quantization error perturbs the current network output. Since each updated state feeds into the next step, this perturbation also shifts the state distribution visited later in the reverse trajectory~\citep{he2023ptqd,tang2024pcr}. As quantization errors accumulate along the reverse process, low-bit calibration becomes much more challenging than in feed-forward networks.

Reconstruction-based PTQ commonly inherits the layer- or block-wise partitioning used in feed-forward network quantization, taking internal structural boundaries as reconstruction units and matching full-precision and quantized features at those boundaries~\citep{nagel2020adaround,li2021brecq,wei2022qdrop}. Diffusion-oriented methods extend this approach to address timestep coverage and sampling-timestep variation~\citep{shang2023ptq4dm,li2023qdiffusion}, temporal features~\citep{huang2024tfmqdm}, and channel-wise activation outliers~\citep{wu2024ptq4dit,lee2025dmq}. These advances improve the reconstruction accuracy of local quantizers. However, most methods still treat individual layers or blocks as separate calibration tasks, giving rise to two interrelated limitations of local reconstruction (Fig.~\ref{fig:motivation_objective_cache}). Calibrating layers or blocks independently requires separately caching reference inputs, full-precision outputs, and auxiliary states at different boundaries and repeatedly solving local reconstruction problems, increasing calibration cost in terms of both memory and runtime. In high-resolution diffusion tasks such as super-resolution~\citep{li2022srdiff,yue2023resshift,wang2024stablesr}, the reconstruction of edges and structural details relies on high-resolution states and dense spatial features, making feature caching during local-reconstruction calibration increasingly expensive. Consider EDiffSR~\citep{xia2024ediffsr} and FastDiffSR~\citep{meng2024fastdiffsr}, whose denoisers contain only about $1/42$ and $1/36$ of the parameters of the Stable Diffusion U-Net~\citep{rombach2022ldm}. Nevertheless, representative FP32 local-target caches reach 120 and 140~GiB, or $25.6\times$ and $29.9\times$ the Stable Diffusion reference, respectively (see Fig.~\ref{fig:motivation_objective_cache}a).

\begin{figure}[t]
\centering
\includegraphics[width=0.95\columnwidth,trim=0 3pt 0 5pt,clip]{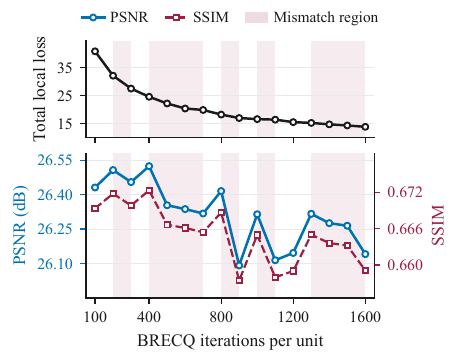}
\caption{Local reconstruction loss and final restoration quality on E$^2$DiffSR. Shading marks adjacent budgets for which local loss decreases while PSNR and SSIM both degrade}
\label{fig:supervision-mismatch}
\vspace{-4pt}
\end{figure}

Beyond its memory cost, local reconstruction mismatches the actual state update at inference in a subtler way (Fig.~\ref{fig:motivation_objective_cache}b). Local feature matching does not measure the combined effect of quantization errors on the next state after propagation through the complete denoiser and the native sampling update. A quantization residual introduced at one operator is transformed by the remaining denoiser and by the native sampler before it affects the next state, and residuals introduced at different locations interact with one another. Consequently, reducing local feature losses does not guarantee improved final restoration quality. Figure~\ref{fig:supervision-mismatch} illustrates this effect using block-wise local reconstruction with BRECQ~\citep{li2021brecq} as a representative prototype. On E$^2$DiffSR~\citep{wu2025ldcsr} under 4-bit weight and activation (W4A4) quantization, increasing the per-unit reconstruction budget reduces the summed local loss monotonically. However, the final PSNR and SSIM~\citep{wang2004ssim} degrade across several adjacent settings and trend downward at larger budgets. Thus, intermediate-feature loss does not reliably reflect how quantization errors propagate through native reverse transitions and affect final restoration quality.

These observations motivate redesigning the reconstruction objective to reflect the actual state update in diffusion inference. To this end, we propose \textbf{T}ransition \textbf{R}econstruction for \textbf{Q}uantizing \textbf{D}iffusion \textbf{M}odels (\method{}), a PTQ framework that uses the native next state as the reconstruction target rather than intermediate layer or block features. Through \textbf{D}enoising \textbf{T}ransition \textbf{R}econstruction (DTR), \method{} passes the outputs of the full-precision and quantized denoisers through the same native sampling update under a shared current state, condition, timestep, and sampling innovation, and measures their discrepancy directly in the next-state space. This formulation captures the combined effect of quantization errors after propagation through the complete denoiser and the native reverse transition, and avoids per-boundary feature caching and repeated local reconstruction.

Solving for the quantization parameters also requires accounting for cross-site error coupling through shared downstream computation, which is difficult to coordinate when reconstruction units are optimized independently. The DTR objective provides a common optimization signal for all eligible quantization sites. Building on this signal, we introduce \textbf{T}ransition-Guided \textbf{Q}uantization \textbf{S}olver (TQS), which combines equivalent channel scaling and quantization-path-aware initialization with joint optimization of quantization parameters across the denoiser. During joint optimization, TQS activates all eligible quantization sites in the same forward pass and jointly updates equivalent channel scales, per-weight rounding parameters, weight scales, and timestep-conditioned activation grids, thereby accounting for cross-site error coupling during parameter solving.

We summarize our main contributions as follows:
\begin{itemize}
\item We formulate quantization error propagation through the model-native reverse transition, quantify the contributions of individual quantization sites and their cross-site interactions to transition risk, and track the drift between full-precision and quantized reverse trajectories (Sect.~\ref{subsec:error_propagation_coupling} and Sect.~\ref{subsec:empirical_transition}). Grounded in this analysis, we introduce \method{}, combining DTR and TQS to reconstruct the native next state and jointly solve denoiser quantization parameters (Sect.~\ref{sec:trecq_dm_method}).
\item Under W4A4 quantization, \method{} achieves the best PSNR, SSIM, and LPIPS~\citep{zhang2018lpips} among compared methods on six U-Net and Diffusion Transformer (DiT) backbones across natural-image and remote-sensing benchmarks, and generalizes effectively to text-to-image generation on Stable Diffusion v1.4 (Sect.~\ref{sec:experiments}).
\item In calibration efficiency comparisons, \method{} achieves the shortest calibration time, up to $3.75\times$ faster than the fastest baseline, and reduces peak memory by $20.9\%$--$73.4\%$ on the evaluated backbones. Native INT4 deployment provides $2.91$--$4.55\times$ denoiser speedup and $6.19$--$6.48\times$ denoiser storage compression (Sect.~\ref{subsec:efficiency_deployment_ablation}).
\end{itemize}

\section{Related Work}
\label{sec:related_work}
\subsection{Local Reconstruction Granularity}
\label{subsec:local_supervision_granularity}
Model quantization is commonly divided into quantization-aware training and PTQ, depending on whether pretrained weights are retrained or kept frozen. Beyond mixed-precision bit-width allocation~\citep{wang2024mpqijcv}, reconstruction-based PTQ compensates discretization error with a small calibration set and differs mainly in how it partitions internal network boundaries. Early works expand the reconstruction unit from individual layers~\citep{nagel2020adaround} to residual blocks~\citep{li2021brecq} and grouped block packs~\citep{li2025packptq}, and QDrop~\citep{wei2022qdrop} further introduces stochastic activation dropping during block reconstruction. For dense image super-resolution, specialized PTQ methods refine quantization boundaries and outlier handling for heavy-tailed spatial activations~\citep{tu2023ptqsr,liu2024twodquant,wang2025outlier}, and QEP~\citep{arai2025qep} propagates previously quantized activations sequentially into layer-wise reconstruction to reduce cross-layer error accumulation. Regardless of unit size or input propagation rule, all of these approaches still supervise intermediate features at internal boundaries. On high-resolution diffusion restoration backbones, this local supervision overlooks how errors from different operators interact after passing through the remaining denoiser and native sampler, and incurs heavy per-boundary feature caching with repeated local solves. How to supervise whole-denoiser PTQ directly at the model-native reverse transition therefore remains an open issue, which we address in Sect.~\ref{subsec:dtr}.
\subsection{Diffusion-Aware and Trajectory-Level PTQ}
\label{subsec:diffusion_aware_ptq}
Diffusion models invoke a shared denoiser across reverse steps~\citep{ho2020ddpm,song2021ddim}, and diffusion restoration backbones span pixel, residual, and latent spaces with dense spatial features~\citep{li2022srdiff,saharia2023sr3,yue2023resshift,wang2024sinsr,li2025diffsurvey}. Accordingly, diffusion-oriented PTQ has developed along backbone- and task-specific lines. For U-Net denoisers, calibration-sampling schemes~\citep{shang2023ptq4dm,li2023qdiffusion} and temporal-block designs~\citep{huang2024tfmqdm,huang2025tcaqdm} are complemented by time-dependent quantizers and noise-estimation mimicking~\citep{li2023qdm,so2023tdq,wang2024apqdm}, early-step sensitivity allocation~\citep{kim2023earlyrobustness,mills2025qua2sedimo}, sampler noise correction~\citep{he2023ptqd}, and gradient-aligned timestep reweighting~\citep{hoang2026gradient}. For DiT denoisers~\citep{peebles2023dit}, PTQ4DiT~\citep{wu2024ptq4dit}, ViDiT-Q~\citep{zhao2025viditq}, and Q-DiT~\citep{chen2025qdit} mitigate channel outliers and activation shifts via channel balancing, granularity allocation, and dynamic quantization. For high-resolution restoration with generative priors and DiT backbones~\citep{wang2024stablesr,duan2025dit4sr}, recent quantizers adapt scaling or binarization to one-step restoration~\citep{zhu2025passionsr,liu2025bimacosr} or introduce hierarchical low-rank compensation with mixed precision~\citep{zhang2026qdit4sr}. In practice, most of these methods still calibrate isolated units with timestep heuristics or depend on mixed precision and auxiliary structures.

Trajectory-level studies further examine how stepwise quantization errors accumulate along the reverse process. One group adapts calibration inputs or inference dynamics along the trajectory through progressive calibration~\citep{tang2024pcr}, cross-timestep distillation~\citep{li2025ctec}, and online or sampler-side drift compensation~\citep{liu2026tcec,ryu2026qdrift}. Another group supervises model or trajectory outputs via multi-step DDIM endpoint simulation~\citep{lee2025accuquant}, selective weight fine-tuning~\citep{wang2025quest}, and trajectory-direction alignment~\citep{zeng2026samplingaware}. Mixed-precision and binarized diffusion quantizers have also been explored for ultra-low-bit and few-step settings~\citep{sui2024bitsfusion,zhao2024mixdq,zheng2024bidm}. Even when error accumulation is modeled explicitly, these pipelines typically rely on multi-step unrolling, online drift compensation, or selective weight updates. A unified PTQ treatment of cross-site error propagation across diverse diffusion state spaces, denoiser architectures, and step schedules has received little attention, and is the focus of \method{} (Sect.~\ref{sec:trecq_dm_method}).
\subsection{Equivalent Reparameterization and Execution-Side Compensation}
\label{subsec:equivalent_reparam_execution}
To mitigate heavy-tailed activations before low-bit discretization, prior work follows two main strategies. The first redistributes dynamic range via mathematically equivalent transformations, covering cross-layer weight equalization and activation-to-weight migration~\citep{nagel2019dfq,xiao2023smoothquant}, learnable scaling with clipping and Hadamard rotations~\citep{shao2024omniquant,ashkboos2024quarot}, and vision-transformer reparameterization~\citep{li2023repqvit}. In diffusion models, related transformations include channel balancing and enhanced smoothing~\citep{wu2024ptq4dit,dong2025ditas}, learned or adaptive scaling~\citep{lee2025dmq,zhu2025passionsr}, and timestep-aware rotations~\citep{shao2026trdq}. Because these scales are calibrated statically or within isolated units, they do not reflect downstream cross-site error coupling. The second strategy compensates outliers on the execution side. For example, SVDQuant~\citep{li2025svdquant} absorbs activation outliers with an auxiliary 16-bit low-rank branch, and SegQuant~\citep{zhang2026segquant} partitions linear operators with polarity-asymmetric dual-scale quantization. These compensators preserve accuracy at low bit-widths, but they add auxiliary high-precision paths or specialized graph splitting at inference. Consequently, existing methods leave a trade-off between transition-aware outlier mitigation and compatibility with standard native low-bit execution, which TQS aims to resolve (Sect.~\ref{subsec:tqs} and Sect.~\ref{subsec:efficiency_deployment_ablation}).

\section{TRecQ-DM}
\label{sec:trecq_dm_method}
Although diffusion models may adopt different state representations, prediction semantics, and sampling equations, their native state updates can be expressed in a common reverse-transition form. In \method{}, we formulate quantization as a perturbation of the model-native reverse transition, making the reconstruction objective independent of a particular denoiser prediction parameterization or sampling equation. Using this formulation, we analyze why lower local feature losses do not necessarily produce a smaller native next-state discrepancy. In this section, we first introduce the diffusion process and notation, then analyze quantization error propagation and cross-site error coupling before presenting DTR and TQS. We conclude with empirical measurements of cross-site interactions and reverse-trajectory drift (Sect.~\ref{subsec:empirical_transition}). Detailed derivations and proofs are provided in Appendix~\ref{app:analysis}.
\subsection{Preliminaries}
\label{subsec:preliminaries}
Diffusion models generate samples through a sequence of reverse state updates~\citep{ho2020ddpm,song2021ddim}. Let $X_t\in\mathcal X_t\subseteq\mathbb R^{m_t}$ denote the state at timestep $t$, and let $C\sim p_C$ denote the observed condition. Depending on the backbone, the state $X_t$ may reside in pixel, residual~\citep{yue2023resshift}, or latent space~\citep{rombach2022ldm}, and the denoiser may adopt a U-Net or transformer architecture~\citep{duan2025dit4sr}. The condition $C$ supplies task-specific guidance (e.g., a low-resolution image for super-resolution or an encoded text prompt for text-to-image generation).

At timestep $t$, the full-precision denoiser with pretrained parameters $\theta$ produces $y_t=\mathcal D_\theta(x_t,c,t)$. Depending on the formulation, $y_t$ may represent predicted noise, a clean-state estimate, or a velocity field along the generation trajectory. The native sampler maps this prediction to the next state through the reverse update
\begin{equation}
 X_{t-1}=\Phi_t\!\left(
 X_t,C,\mathcal D_\theta(X_t,C,t),\zeta_t\right),
 \qquad \zeta_t\sim\nu_t.
 \label{eq:native_update}
\end{equation}
Here $\Phi_t$ denotes the native reverse update, including the model-specific conversion of the prediction, update coefficients, and other sampling operations such as clipping or guidance. The variable $\zeta_t\sim\nu_t$ supplies any random input required by the update. Starting from the model-specific initial state $X_T$, reverse sampling iterates Eq.~\eqref{eq:native_update} for $t=T,\ldots,1$ to produce $X_0$, inducing the conditional marginal distribution $\rho_t^\theta(\cdot\mid c)$ of $X_t$ along the full-precision trajectory.

PTQ keeps the pretrained weights $\theta$ fixed and calibrates their low-bit representations together with activation quantizers~\citep{nagel2019dfq}. We write the quantized denoiser as $\widehat{\mathcal D}_\Theta$, where $\Theta$ collects the quantization parameters over the set $\mathcal E$ of eligible operators and $(b_W,b_A)$ denote the weight and activation bit-widths. Replacing $\mathcal D_\theta$ with $\widehat{\mathcal D}_\Theta$ in Eq.~\eqref{eq:native_update} gives the quantized reverse update under the same native sampling rule.
\subsection{Quantization Error Propagation and Coupling}
\label{subsec:error_propagation_coupling}
To evaluate how quantization alters a single reverse step, we need to separate discretization error from sampler stochasticity and align both transitions on a common footing. For a fixed $(t,x,c)$, we draw a shared innovation $\zeta\sim\nu_t$ and apply the same realization to both updates, forming a conditional coupling (Appendix~\ref{app:analysis}) that yields the synchronized next states
\begin{equation}
  \begin{aligned}
  U_t&=\Phi_t\bigl(x,c,\mathcal D_\theta(x,c,t),\zeta\bigr),\\
  V_t&=\Phi_t\bigl(x,c,\widehat{\mathcal D}_\Theta(x,c,t),\zeta\bigr).
  \end{aligned}
  \label{eq:synchronous_states}
\end{equation}
We equip the timestep-$t$ state space with the dimension-normalized norm $\|u\|_t=\frac{1}{\sqrt{m_t}}\|u\|_2$ and inner product $\langle u,v\rangle_t=\frac{1}{m_t}u^\top v$, making state discrepancies invariant to state dimensionality. Under this norm, the transition risk at $(t,x,c)$ is
\begin{equation}
  r_t(x,c;\Theta)
  =\mathbb E_{\zeta\sim\nu_t}\!\left[\|V_t-U_t\|_{t-1}^2\right].
  \label{eq:local_transition_risk}
\end{equation}
A natural alternative is to match denoiser outputs directly via $\|\widehat{\mathcal D}_\Theta(x,c,t)-\mathcal D_\theta(x,c,t)\|_2^2$, as in noise-mimicking PTQ~\citep{li2023qdm}. However, native samplers rescale and transform denoiser predictions using timestep-dependent coefficients and nonlinear sampling operations. As shown in Appendix~\ref{app:local_geometry}, measuring the discrepancy after $\Phi_t$ induces a state- and timestep-dependent metric $G_t$ on denoiser output perturbations, weighting prediction errors according to their actual next-state impact. Aggregating $r_t$ over the full-precision marginals $\rho_t^\theta(\cdot\mid c)$ with timestep weights $\omega_t>0$ ($\sum_{t=1}^{T}\omega_t=1$) gives the population reconstruction objective
\begin{equation}
  \mathcal R_{\mathrm{tr}}(\Theta)
  =\sum_{t=1}^{T}\omega_t\,
  \mathbb E_C\,
  \mathbb E_{X_t\sim\rho_t^\theta(\cdot\mid C)}
  [\,r_t(X_t,C;\Theta)\,].
  \label{eq:population_transition_risk}
\end{equation}
Controlling this one-step population objective also governs multi-step generation fidelity. Under finite-horizon drift propagation (Theorem~\ref{thm:finite_horizon_stability} in Appendix~\ref{subsec:finite_horizon_stability}), $\mathcal R_{\mathrm{tr}}(\Theta)^{1/2}$ upper-bounds both the synchronized terminal state drift $\delta_0$ and the terminal conditional 2-Wasserstein distance $d_0$ at $t=0$. Moreover, since each $r_t$ already embeds the sampler's step-dependent scaling, Eq.~\eqref{eq:population_transition_risk} reflects cross-timestep error sensitivity from the native update instead of relying on hand-crafted timestep heuristics~\citep{kim2023earlyrobustness,hoang2026gradient}.

\begin{figure}[t]
  \centering
  \includegraphics[width=0.95\columnwidth]{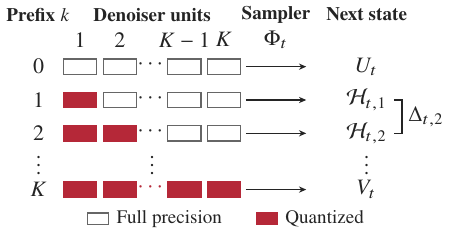}
  \caption{Illustration of prefix-ordered hybrid replacement at a fixed reverse step $t$. Full-precision units (white) are sequentially replaced by quantized units (red) to compute $\Delta_{t,k}$ in Eq.~\eqref{eq:exact_interactions}}
  \label{fig:hybrid_prefix}
\end{figure}

Conventional PTQ methods do not optimize $\mathcal R_{\mathrm{tr}}(\Theta)$ directly. Instead, they partition the denoiser into layers or blocks and reconstruct intermediate features locally~\citep{li2021brecq,wei2022qdrop,li2023qdiffusion}. We analyze why lower local feature losses can still produce large transition errors by replacing the denoiser's $K$ full-precision reconstruction units with their quantized counterparts in a given order (Fig.~\ref{fig:hybrid_prefix}). Let $\mathcal H_{t,k}$ denote the next state when the first $k$ units are quantized and the remaining units stay in full precision, and let $\Delta_{t,k}=\mathcal H_{t,k}-\mathcal H_{t,k-1}$. Since $\mathcal H_{t,0}=U_t$ and $\mathcal H_{t,K}=V_t$, telescoping gives $V_t-U_t=\sum_{k=1}^{K}\Delta_{t,k}$ (Appendix~\ref{subsec:exact_hybrid_decomposition}), so the transition risk can be decomposed exactly as
\begin{equation}
  \begin{aligned}
  r_t(x,c;\Theta)
  ={}&\sum_{k=1}^{K}\mathbb E_\zeta\|\Delta_{t,k}\|_{t-1}^2\\
  &+2\sum_{1\le i<j\le K}\mathbb E_\zeta
  \langle\Delta_{t,i},\Delta_{t,j}\rangle_{t-1}.
  \end{aligned}
  \label{eq:exact_interactions}
\end{equation}
The diagonal term $\sum_{k=1}^K\mathbb E_\zeta\|\Delta_{t,k}\|_{t-1}^2$ measures each unit's quantization impact after propagation through the remaining full-precision network and the native sampler. The cross term $2\sum_{i<j}\mathbb E_\zeta\langle\Delta_{t,i},\Delta_{t,j}\rangle_{t-1}$ captures how perturbations from distinct sites interact in the next-state space. Notably, this cross term is signed. When perturbations align constructively, it amplifies the total transition risk beyond the sum of individual contributions. When they oppose one another, negative cross terms partially cancel residual errors. Even sequential error-propagation schemes such as QEP~\citep{arai2025qep}, which pass quantized activations forward across layers, still supervise each layer locally and cannot coordinate downstream cross terms. DTR thus replaces intermediate-boundary matching with the native next-state discrepancy as a unified reconstruction objective.

\begin{figure}[t]
  \centering
  \includegraphics[width=0.95\columnwidth]{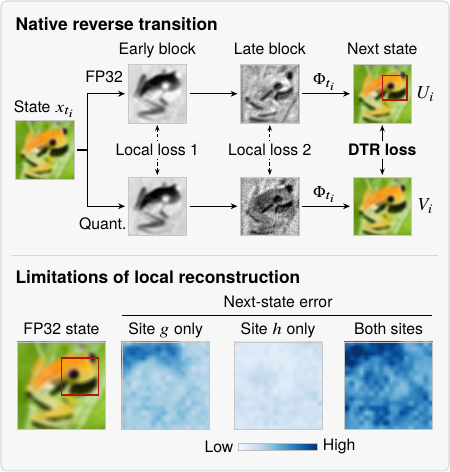}
  \caption{Reconstruction objectives and cross-site error coupling at a fixed reverse step $t_i$. Top: local reconstruction supervises intermediate block features, whereas DTR aligns the native next states $U_i$ and $V_i$. Bottom: zoomed next-state error maps illustrating error amplification under joint quantization of sites $g$ and $h$}
  \label{fig:dtr_coupling}
\end{figure}

This objective mismatch also alters the parameter optimization landscape. Let $\mathcal E\subseteq\{1,\dots,K\}$ index the eligible quantization sites among these units, and let $e=(e_g)_{g\in\mathcal E}$ collect their output perturbations around the full-precision execution. Let $P_{t,g}$ be the Jacobian propagating $e_g$ to the denoiser output, and $J_t$ the sampler Jacobian with respect to that output, both evaluated at the full-precision execution. The sampler induces $G_t=\mathbb E_\zeta[J_t^\top J_t]/m_{t-1}$, which defines the cross-site curvature blocks $H_{t,gh}=P_{t,g}^\top G_tP_{t,h}$. Since $H_{t,hg}=H_{t,gh}^{\top}$, the gradient of the local quadratic approximation $r_t^{(2)}(e)$ with respect to $e_g$ takes the coupled form
\begin{equation}
  \nabla_{e_g}r_t^{(2)}(e)=2H_{t,gg}e_g+2\sum_{h\neq g}H_{t,gh}e_h.
  \label{eq:coupled_site_gradient}
\end{equation}
Here the first term contracts $e_g$ under site $g$'s own propagated curvature, and the second term rotates the update direction to compensate residual errors $e_h$ at other sites (Fig.~\ref{fig:dtr_coupling}). Any separable local objective omits the off-diagonal blocks $H_{t,gh}$ and cannot coincide with $r_t^{(2)}$ whenever cross-site coupling is nonzero (Proposition~\ref{prop:separable_limitation} in Appendix~\ref{app:local_geometry}), so optimizing sites independently can drive a single block toward a locally accurate state that increases the combined transition error. TQS therefore activates all eligible quantization sites together and jointly optimizes their parameters under the shared DTR risk.
\subsection{Denoising Transition Reconstruction}
\label{subsec:dtr}
Since activation and state statistics vary strongly along the reverse process~\citep{shang2023ptq4dm,li2023qdiffusion}, evaluating the population objective in Eq.~\eqref{eq:population_transition_risk} requires calibration inputs drawn across the native denoising schedule. We construct a calibration set $\mathcal C=\{\xi_i\}_{i=1}^{N_{\mathrm{cal}}}$ from selected steps of full-precision reverse trajectories, where each record $\xi_i=(x_{t_i},c_i,t_i)$ stores the state, condition, and timestep. For each record, the full-precision and quantized denoiser responses are
\begin{equation}
  \begin{aligned}
  y_i^{\mathrm{fp}}&=\mathcal D_\theta(x_{t_i},c_i,t_i),\\
  y_i^q(\Theta)&=\widehat{\mathcal D}_{\Theta}(x_{t_i},c_i,t_i).
  \end{aligned}
  \label{eq:reference_candidate_denoisers}
\end{equation}
Applying Eq.~\eqref{eq:synchronous_states} with a shared innovation $\zeta_i\sim\nu_{t_i}$ produces the synchronized next states $U_i=\Phi_{t_i}(x_{t_i},c_i,y_i^{\mathrm{fp}},\zeta_i)$ and $V_i=\Phi_{t_i}(x_{t_i},c_i,y_i^q(\Theta),\zeta_i)$ (Fig.~\ref{fig:dtr_coupling}). During the single offline sampling pass that generates $\mathcal C$, we save $y_i^{\mathrm{fp}}$ with $\xi_i$ and reuse it throughout calibration, avoiding both repeated teacher forward passes and per-boundary intermediate feature caches (Fig.~\ref{fig:motivation_objective_cache}a). Because both paths share the exact tuple $(x_{t_i},c_i,t_i,\zeta_i)$, the difference $V_i-U_i$ isolates the effect of quantized computation. Assigning record weights $\widehat\omega_i>0$ that sum to one and match the timestep weights $\omega_{t_i}$ gives the empirical transition risk
\begin{equation}
  \widehat{\mathcal R}_{\mathrm{tr}}(\Theta)
  =\sum_{i=1}^{N_{\mathrm{cal}}}\widehat\omega_i\,
  \mathbb E_{\zeta_i}\Bigl[\|V_i-U_i\|_{t_i-1}^2\Bigr].
  \label{eq:empirical_transition_risk}
\end{equation}

For deterministic updates or shared additive innovations, $\zeta_i$ cancels exactly in the synchronized difference $V_i-U_i$, so the inner expectation is evaluated analytically without extra sampling noise in the gradients. Thus, the empirical risk in Eq.~\eqref{eq:empirical_transition_risk} estimates the population objective in Eq.~\eqref{eq:population_transition_risk} over the recorded reverse states.

A key design trade-off in trajectory-aware diffusion PTQ is whether to unroll multiple reverse steps during calibration~\citep{lee2025accuquant}, progressively recalibrate along quantized rollouts~\citep{tang2024pcr}, or add online drift correction at inference~\citep{he2023ptqd,liu2026tcec}. Multi-step unrolling scales backpropagation memory and runtime with the rollout horizon and can amplify gradient variance across discrete quantizers, while online drift correctors alter inference dynamics or require auxiliary runtime statistics. Anchoring DTR on single-step synchronized transitions avoids both overheads. Backpropagation remains confined to one denoiser pass per update, inference follows the unmodified native sampler, and Theorem~\ref{thm:finite_horizon_stability} ensures that reducing the one-step transition risk lowers the finite-horizon trajectory drift bound.

\subsection{Transition-Guided Quantization Solver}
\label{subsec:tqs}
DTR defines the reconstruction objective, and we design TQS to solve the quantization parameters of the entire denoiser under that objective. Directly optimizing low-bit quantizers across an entire network from naive min--max ranges is poorly conditioned due to severe initial clipping from heavy-tailed spatial activations and cross-channel outliers~\citep{tu2023ptqsr,wu2024ptq4dit}. TQS addresses this by pairing equivalent channel scaling and quantization-path-aware initialization with joint optimization of all trainable parameters.

For a scalar weight or input activation $a$, the standard $b$-bit uniform affine quantizer takes the form
\begin{equation}
  \begin{aligned}
  &\mathcal Q_b(a;\Delta_q,z) \\
  &\quad=\Delta_q\Bigl(
  \operatorname{clip}_{[0,2^b-1]}\!
  \Bigl(\Bigl\lfloor\frac{a}{\Delta_q}\Bigr\rceil+z\Bigr)-z
  \Bigr),
  \end{aligned}
  \label{eq:uniform_affine_quantizer}
\end{equation}
where $\Delta_q>0$ is the quantization step size, $z$ is the zero-point, and $\lfloor\cdot\rceil$ denotes nearest-integer rounding. Because activations vary dynamically across inputs and timesteps, they use nearest-integer rounding for fast online discretization. Weights are static once calibrated, so we replace nearest rounding with per-weight learnable rounding~\citep{nagel2020adaround}, using rounding logits $\alpha_\ell$ for operator $\ell$ to learn whether each weight rounds up or down. Unlike nearest rounding, which discretizes each weight in isolation, learnable rounding lets individual weights shift across grid boundaries to offset correlated errors without adding inference cost.

\begin{figure}[t]
  \centering
  \includegraphics[width=0.95\columnwidth]{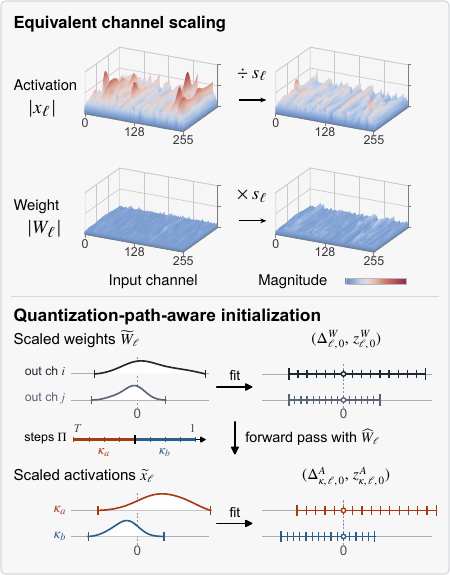}
  \caption{Equivalent channel scaling and quantization-path-aware initialization in TQS. Top: rescaling activations and weights suppresses activation outliers and balances weight ranges. Bottom: weight grids are initialized on scaled weights, and timestep-grouped activation grids are then initialized with quantized weights}
  \label{fig:tqs_grids}
\end{figure}

\runin{Equivalent channel scaling.}
Input activations vary widely in magnitude across channels, while each operator shares one weight grid per output channel over all input channels. To balance quantization difficulty between activations and weights without altering the full-precision operator output, we apply the equivalent reparameterization~\citep{xiao2023smoothquant}
\begin{equation}
  \begin{aligned}
  \widetilde x_\ell&=S_\ell^{-1}x_\ell,\\
  \widetilde W_\ell&=W_\ell S_\ell,\\
  \widetilde W_\ell\star\widetilde x_\ell+b_\ell
  &=W_\ell\star x_\ell+b_\ell.
  \end{aligned}
  \label{eq:equivalent_scale_transform}
\end{equation}
Here $\star$ denotes the linear or convolutional operator, $b_\ell$ is its bias vector, and $S_\ell=\operatorname{diag}(s_\ell)$ is the diagonal matrix of input-channel scales $s_\ell$. Prior smoothing methods typically determine channel scales from static activation--weight heuristics or tune them under isolated block losses~\citep{shao2024omniquant,lee2025dmq}, which cannot capture how rescaling one operator interacts with downstream layers and the native sampler. In TQS, we first initialize $s_\ell$ based on per-channel quantiles of the absolute activations to suppress extreme channel disparities before grid initialization while avoiding sensitivity to isolated spatial spikes (Fig.~\ref{fig:tqs_grids}). During joint optimization, updating $s_\ell$ under DTR reshapes each output row of $\widetilde W_\ell=W_\ell S_\ell$ across input channels, dynamically balancing weight and activation quantization errors under the shared per-output-channel weight grids.

\runin{Quantization-path-aware initialization.}
Activation distributions in diffusion denoisers shift markedly across denoising timesteps~\citep{so2023tdq,huang2025tcaqdm}. Sharing one static activation grid across the entire trajectory forces overly wide ranges that waste low-bit levels on benign steps, while assigning an independent grid to every timestep can overfit limited calibration records on long-horizon samplers and increase parameter overhead. Since activations evolve smoothly across adjacent reverse steps, we partition each backbone's native sampling order into contiguous timestep groups $\Pi$ whose steps share an activation grid. We assign per-output-channel grids to weights and index activation grids by input channel and timestep group $\kappa(t)$ (Fig.~\ref{fig:tqs_grids}),
\begin{equation}
  \begin{aligned}
  \Delta_\ell^W&=\Delta_{\ell,0}^W\odot\exp(v_\ell^W),\\
  z_\ell^W&=z_{\ell,0}^W,\\
  \Delta_{\kappa,\ell}^A&=\Delta_{\kappa,\ell,0}^A\odot\exp(v_{\kappa,\ell}^A),\\
  z_{\kappa,\ell}^A&=z_{\kappa,\ell,0}^A+o_{\kappa,\ell}^A,
  \end{aligned}
  \label{eq:quantization_grids}
\end{equation}
where $\odot$ denotes element-wise multiplication and $\kappa=\kappa(t)\in\mathcal K_\Pi$ indexes the activation group assigned to timestep $t$ with group index set $\mathcal K_\Pi$. Standard PTQ typically initializes activation ranges on the full-precision network. At low bit-widths, however, quantizing the weights immediately perturbs downstream feature distributions, causing full-precision activation ranges to mismatch the actual inputs seen during quantized execution. We therefore adopt a sequential quantization-path-aware order. We first initialize each weight grid $(\Delta_{\ell,0}^W,z_{\ell,0}^W)$ from the per-output-channel range of the scaled weights $\widetilde W_\ell$, and then measure each initial activation grid $(\Delta_{\kappa,\ell,0}^A,z_{\kappa,\ell,0}^A)$ along the forward pass with quantized weights. Parameterizing step sizes multiplicatively via $\exp(v_\ell^W)$ and $\exp(v_{\kappa,\ell}^A)$ guarantees $\Delta_q>0$, provides scale-invariant updates across layers with widely varying magnitudes, and recovers the exact initialized grids at $v=0$. Since weights already have per-weight learnable rounding, we use their initialized zero-points $z_{\ell,0}^W$. Activations instead use nearest-integer rounding and can undergo asymmetric distribution shifts across timesteps, so we learn an activation zero-point offset $o_{\kappa,\ell}^A$ for each timestep group.
\runin{Joint optimization.}
Within every operator, the channel scales $s_\ell$, grid step sizes, zero-point offsets, and weight rounding decisions are tightly coupled. Adjusting $s_\ell$ alters the optimal clipping range and rounding boundary of each weight row, and adapting $(v_{\kappa,\ell}^A,o_{\kappa,\ell}^A)$ accommodates the resulting activation range shift. We therefore collect all trainable quantization parameters across the eligible operators $\ell\in\mathcal E$ into a unified optimization state
\begin{equation}
  \Theta_q
  =\Bigl\{\alpha_\ell,\,v_\ell^W,\,
  \{v_{\kappa,\ell}^A,o_{\kappa,\ell}^A\}_{\kappa\in\mathcal K_\Pi},\,s_\ell\Bigr\}_{\ell\in\mathcal E}.
  \label{eq:optimization_state}
\end{equation}
Here $\Theta_q$ parameterizes the quantized denoiser $\widehat{\mathcal D}_{\Theta_q}$ during calibration. Aside from the per-weight rounding logits $\alpha_\ell$, which can be folded into the quantized weights after calibration, all remaining parameters in $\Theta_q$ are channel-wise and add minor storage overhead compared to the denoiser weights. Starting from the initialized grids and channel scales, we minimize the empirical transition risk jointly over $\Theta_q$,
\begin{equation}
  \Theta_q^\star=\operatorname*{arg\,min}_{\Theta_q}
  \widehat{\mathcal R}_{\mathrm{tr}}(\Theta_q).
  \label{eq:tqs_joint_optimization}
\end{equation}
Optimizing $\Theta_q$ simultaneously over shuffled calibration records coordinates both intra-operator trade-offs and cross-site error coupling within a single optimization budget. We then instantiate the deployed quantized denoiser $\widehat{\mathcal D}_\Theta$ from the optimized state $\Theta_q^\star$, and summarize the complete calibration procedure in Algorithm~\ref{alg:trecq_dm}.
\begin{algorithm}[t]
\caption{\method{} calibration}
\label{alg:trecq_dm}
\footnotesize
\algrenewcommand\algorithmicrequire{\textbf{Input:}}
\algrenewcommand\algorithmicensure{\textbf{Output:}}
\begin{algorithmic}
\Require full-precision denoiser $\mathcal D_\theta$, native updates $\{\Phi_t,\nu_t\}_{t=1}^{T}$, unlabeled calibration conditions, eligible set $\mathcal E$, bit-widths $(b_W,b_A)$, partition $\Pi$ ($\kappa(t)\in\mathcal K_\Pi$), iterations $N_{\mathrm{iter}}$
\Ensure deployed quantized denoiser $\widehat{\mathcal D}_\Theta$
\Statex \textbf{1. Trajectory recording}
\For{each calibration condition $c$}
  \State Initialize $x_T$
  \For{$t = T,\dots,1$}
    \State $y_t^{\mathrm{fp}} \gets \mathcal D_\theta(x_t, c, t)$
    \State Record $(x_t, c, t)$ and $y_t^{\mathrm{fp}}$ into $\mathcal C$ at selected steps
    \State $x_{t-1} \gets \Phi_t(x_t, c, y_t^{\mathrm{fp}}, \zeta_t)$ ($\zeta_t\sim\nu_t$) via Eq.~\eqref{eq:native_update}
  \EndFor
\EndFor
\Statex \vspace{1.5pt}\textbf{2. Scaling and grid initialization}
\State Collect per-channel $|x_\ell|$ quantiles over $\mathcal C$ via $\mathcal D_\theta$
\For{each $\ell \in \mathcal E$}
  \State Initialize $s_\ell$ from quantiles and $\widetilde W_\ell \gets W_\ell\operatorname{diag}(s_\ell)$
  \State Initialize $(\Delta_{\ell,0}^W, z_{\ell,0}^W)$ and $\alpha_\ell$ from $\widetilde W_\ell$, $v_\ell^W \gets 0$
\EndFor
\State Pass $\mathcal C$ through $\mathcal D_\theta$ with quantized weights
\For{each $\ell \in \mathcal E$ and $\kappa \in \mathcal K_\Pi$}
  \State Initialize $(\Delta_{\kappa,\ell,0}^A, z_{\kappa,\ell,0}^A)$ from group-$\kappa$ $\widetilde x_\ell$, $v_{\kappa,\ell}^A, o_{\kappa,\ell}^A \gets 0$
\EndFor
\State Assemble TQS state $\Theta_q$ via Eq.~\eqref{eq:optimization_state}
\Statex \vspace{1.5pt}\textbf{3. Joint optimization}
\For{$n = 1,\dots,N_{\mathrm{iter}}$}
  \State Sample $(\xi_i, y_i^{\mathrm{fp}})\in\mathcal C$ with $\xi_i=(x_{t_i},c_i,t_i)$, $\kappa \gets \kappa(t_i)$
  \State Form active grids via Eq.~\eqref{eq:quantization_grids} for all $\ell\in\mathcal E$
  \State Compute $y_i^q \gets \widehat{\mathcal D}_{\Theta_q}(x_{t_i}, c_i, t_i)$ via Eqs.~\eqref{eq:uniform_affine_quantizer}--\eqref{eq:equivalent_scale_transform}
  \State Draw shared $\zeta_i\sim\nu_{t_i}$
  \State $U_i \gets \Phi_{t_i}(x_{t_i}, c_i, y_i^{\mathrm{fp}}, \zeta_i)$,\quad $V_i \gets \Phi_{t_i}(x_{t_i}, c_i, y_i^q, \zeta_i)$
  \State DTR risk $\mathcal L_i(\Theta_q) \gets \widehat\omega_i\,\|V_i - U_i\|_{t_i-1}^2$ via Eq.~\eqref{eq:empirical_transition_risk}
  \State Update $\Theta_q$ with Adam on $\nabla_{\Theta_q}\mathcal L_i(\Theta_q)$
\EndFor
\Statex \vspace{1.5pt}\textbf{4. Deployment}
\State Set $\Theta_q^\star \gets \Theta_q$, freeze $b_W$-bit weights, and store final grids
\State \Return $\widehat{\mathcal D}_\Theta$
\end{algorithmic}
\end{algorithm}

\begin{figure*}[t]
\centering
\includegraphics[width=0.95\textwidth]{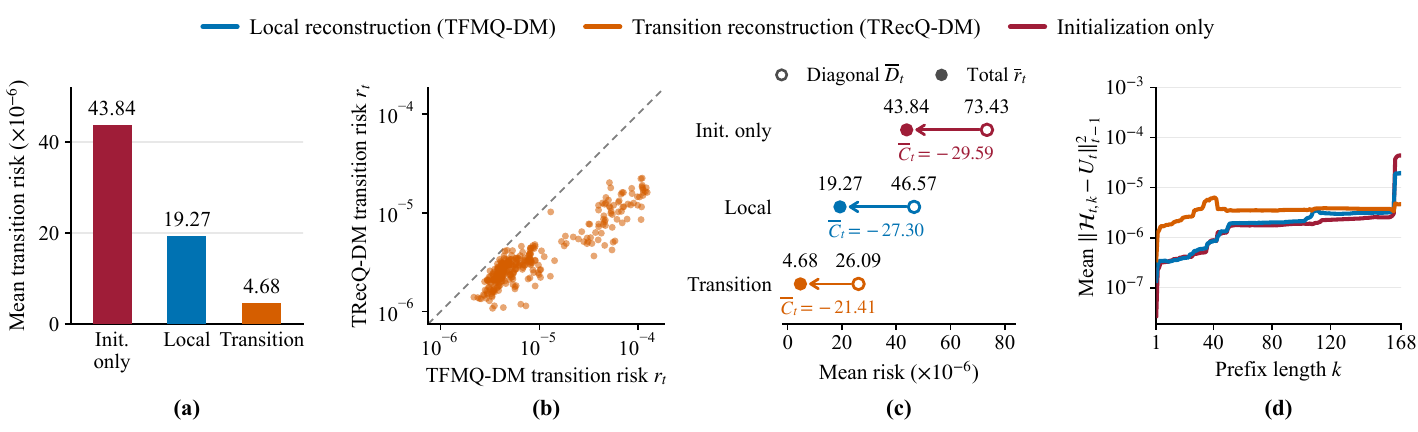}
\caption{Transition reconstruction analysis on EDiffSR. (a) Mean transition risk $\overline{r}_t$. (b) Paired record-wise risks relative to the equality diagonal. (c) Decomposition into diagonal sum $\overline{D}_t$ (hollow circle), cross term $\overline{C}_t$ (arrow), and total risk $\overline{r}_t$ (filled circle). (d) Cumulative prefix risk along the shared hybrid replacement order}
\label{fig:cross-term-ledger}
\end{figure*}
\subsection{Empirical Transition Behavior}
\label{subsec:empirical_transition}
We evaluate the decomposition in Eq.~\eqref{eq:exact_interactions} and multi-step trajectory stability on the 100-step pixel-space EDiffSR denoiser~\citep{xia2024ediffsr} using the protocol in Sect.~\ref{subsec:experimental_setup}.

\runin{Propagated interactions.}
In Fig.~\ref{fig:cross-term-ledger}, we compare initialization only (Sect.~\ref{subsec:tqs}), the local-reconstruction baseline TFMQ-DM~\citep{huang2024tfmqdm}, and \method{} on the same AID calibration records of EDiffSR covering all 100 timesteps and 168 quantization sites. As shown in panel (a), \method{} reduces the mean transition risk by $75.7\%$ against TFMQ-DM and by $89.3\%$ against initialization only. We observe that all paired record-wise risks in panel (b) lie below the equality diagonal, indicating lower risk for \method{} on every evaluated record.

For the fixed hybrid replacement order, we write Eq.~\eqref{eq:exact_interactions} as $r_t=D_t+C_t$, where $D_t$ is the sum of squared replacement contributions and $C_t$ is the cross term, with means $\overline{D}_t$, $\overline{C}_t$, and $\overline{r}_t$ averaged over these calibration records. In panel (c), moving from TFMQ-DM to \method{} reduces the mean diagonal term $\overline{D}_t$ by $44.0\%$, and the mean cross term $\overline{C}_t$ remains negative, changing from $-27.30\times10^{-6}$ to $-21.41\times10^{-6}$. The smaller diagonal term drives the reduction in total risk. However, the less negative cross term offsets part of that reduction. Panel (d) traces the mean cumulative prefix risk $\|\mathcal H_{t,k}-U_t\|_{t-1}^2$ under the hybrid replacement of Fig.~\ref{fig:hybrid_prefix} as the first $k$ sites are quantized. The initialization-only model and TFMQ-DM concentrate discrepancy at the final positions, where a single site contributes about $78\%$ of the total risk in each case. In contrast, the prefix risk of \method{} peaks earlier and then decreases through negative cross-site cancellation.
\begin{figure}[t]
\centering
\includegraphics[width=0.95\columnwidth]{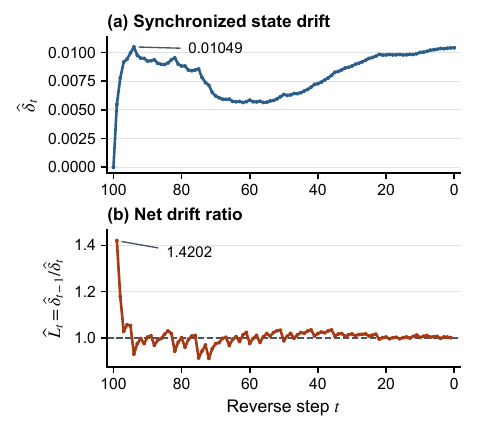}
\caption{Empirical drift along the EDiffSR reverse trajectory. (a) Mean synchronized state drift $\widehat\delta_t$. (b) Adjacent-step net drift ratio $\widehat L_t$ relative to unity}
\label{fig:propagation_stability}
\end{figure}
\runin{Reverse-trajectory drift.}
For $N$ paired trajectories, we let $X_{t,i}$ and $\widehat X_{t,i}$ denote the full-precision and quantized states under shared initial states, conditions, and sampling innovations, and define the mean drift and its adjacent-step net drift ratio as
\begin{equation}
\begin{aligned}
\widehat\delta_t&=\frac{1}{N}\sum_{i=1}^N\|\widehat X_{t,i}-X_{t,i}\|_t,\\
\widehat L_t&=\frac{\widehat\delta_{t-1}}{\widehat\delta_t},\quad t=1,\ldots,T-1,\quad\widehat\delta_t>0.
\end{aligned}
\label{eq:empirical_drift}
\end{equation}
Here $\widehat L_t$ measures the empirical net ratio between adjacent steps, incorporating both propagated prior drift and newly injected one-step quantization error, and complements the theoretical drift-propagation constant $L_t$ in Appendix~\ref{subsec:finite_horizon_stability} (Theorem~\ref{thm:finite_horizon_stability}). In Fig.~\ref{fig:propagation_stability}, mean drift peaks at $0.01049$, ends at $0.01041$, and remains bounded over the evaluated horizon. Normalizing each terminal drift by the norm of its paired full-precision state gives a mean relative drift of $2.35\%$. The net drift ratio has a median of $1.0064$ and a maximum of $1.4202$. We find that drift emerges early from the shared initial state $X_T$ and stays controlled thereafter, with the ratio remaining close to $1$ across most timesteps.
\section{Experiments}
\label{sec:experiments}
\subsection{Experimental Setup}
\label{subsec:experimental_setup}
\runin{Backbones and datasets.}
For natural-image $\times4$ super-resolution, we evaluate the 4-step RealSR checkpoint of ResShift~\citep{yue2023resshift} on ImageNet~\citep{deng2009imagenet}, the pretrained 100-step SRDiff~\citep{li2022srdiff} on DIV2K~\citep{agustsson2017div2k}, and the transformer-based DiT4SR~\citep{duan2025dit4sr} on DIV2K (Sect.~\ref{subsec:natural_image_evaluation}). Across heterogeneous state spaces and sampling schedules on remote-sensing benchmarks, we evaluate 100-step pixel-space EDiffSR~\citep{xia2024ediffsr}, 20-step residual-space FastDiffSR~\citep{meng2024fastdiffsr}, and 4-step latent-space E$^2$DiffSR~\citep{wu2025ldcsr} on AID~\citep{xia2017aid}, UCMerced~\citep{yang2010ucmerced}, and LoveDA~\citep{wang2021loveda} (Sect.~\ref{subsec:remote_sensing_evaluation}). We also evaluate text-to-image generation with Stable Diffusion v1.4~\citep{rombach2022ldm} on MS-COCO~\citep{lin2014coco} (Sect.~\ref{subsec:downstream_and_transfer}).

\runin{Evaluation metrics.}
For image restoration, we report PSNR, SSIM~\citep{wang2004ssim}, and LPIPS~\citep{zhang2018lpips} against the high-resolution (HR) ground truth, where higher PSNR and SSIM and lower LPIPS indicate better fidelity. Models produce $256\times256$ outputs on ImageNet and $512\times512$ outputs on the remaining restoration benchmarks, and four pixels are cropped from each border before metric computation. Downstream segmentation on LoveDA is measured by mean intersection-over-union (mIoU) and overall accuracy (OA), and Stable Diffusion v1.4 generation is evaluated with Inception Score (IS), Fr\'echet Inception Distance (FID)~\citep{salimans2016gans,heusel2017fid}, and paired fidelity against FP32 outputs.

\runin{Calibration protocol and comparison methods.}
We select representative diffusion PTQ baselines based on each denoiser architecture. For U-Net backbones, we compare against five local-reconstruction and time-aware baselines, namely PTQ4DM~\citep{shang2023ptq4dm}, Q-Diffusion~\citep{li2023qdiffusion}, TFMQ-DM~\citep{huang2024tfmqdm}, TCAQ-DM~\citep{huang2025tcaqdm}, and DMQ~\citep{lee2025dmq}. For the transformer-based DiT4SR, we compare against PTQ4DiT~\citep{wu2024ptq4dit}, Q-DiT4SR~\citep{zhang2026qdit4sr}, and Q-DiT~\citep{chen2025qdit}. In our primary evaluation, all eligible Conv and Linear operators inside the denoiser are quantized uniformly to W4A4 without mixed-precision allocation or auxiliary floating-point branches, leaving only model-specific semantic input and output layers in full precision. All compared methods share identical quantization boundaries, unlabeled calibration inputs, and evaluation protocols on each backbone. Beyond W4A4, we provide a W2A2 extreme-low-bit stress test (Appendix~\ref{app:w2a2_extreme_low_bit}) and a five-precision matrix from W8A8 down to W4A4 (Appendix~\ref{app:multi_precision_results}).

\runin{Implementation details.}
All experiments are implemented in PyTorch on NVIDIA RTX A6000 GPUs. On the $\times4$ restoration benchmarks under W4A4, we sample 300--320 calibration records along each backbone's native reverse schedule from full-precision trajectories conditioned on 100--128 low-resolution images. We use Adam to optimize $\Theta_q$ for 1,200--1,280 iterations over shuffled calibration records. The default initial learning rates are $5\times10^{-3}$ for weight and activation log-scale offsets, $10^{-2}$ for rounding logits, $5\times10^{-2}$ for activation zero-point offsets, and $2\times10^{-3}$ for equivalent channel scales. In quality comparisons, weights and activations are mapped to target low-bit integer grids and dequantized to floating point for operator execution so that all quantized methods are assessed under matched operator semantics. Real hardware acceleration is benchmarked separately with native INT4 kernels in Sect.~\ref{subsec:efficiency_deployment_ablation}.
\begin{table}[t]
  \centering
  \setlength{\tabcolsep}{3.3pt}
  \caption{Natural-image W4A4 evaluation on ResShift/ImageNet and SRDiff/DIV2K. Bold and underlining mark the best and second-best quantized results for each backbone}
  \label{tab:natural_image_w4a4_quality}
  \begin{tabular*}{0.95\linewidth}{@{\extracolsep{\fill}}llrrr@{}}
    \toprule
    \thead{Backbone} & \thead{Method} & \thead{PSNR$\uparrow$} & \thead{SSIM$\uparrow$} & \thead{LPIPS$\downarrow$} \\
    \midrule
    ResShift & FP32 & 23.0136 & 0.6205 & 0.2117 \\
    \cmidrule(lr){2-5}
    & Q-Diffusion & 16.3319 & 0.3859 & 0.5895 \\
    & TFMQ-DM & 19.4586 & 0.4146 & 0.5179 \\
    & PTQ4DM & \underline{22.7562} & \underline{0.5907} & \underline{0.2645} \\
    & TCAQ-DM & 20.2759 & 0.4276 & 0.4362 \\
    & DMQ & 20.3934 & 0.4346 & 0.5139 \\
    & \method{} & \textbf{22.8491} & \textbf{0.6198} & \textbf{0.2376} \\
    \midrule
    SRDiff & FP32 & 27.1453 & 0.7690 & 0.1290 \\
    \cmidrule(lr){2-5}
    & Q-Diffusion & 23.5608 & 0.4163 & 0.5417 \\
    & TFMQ-DM & 21.2148 & 0.3430 & 0.6529 \\
    & PTQ4DM & \underline{26.1420} & \underline{0.6558} & \underline{0.3242} \\
    & TCAQ-DM & 23.8499 & 0.5106 & 0.4564 \\
    & DMQ & 24.5418 & 0.5203 & 0.4692 \\
    & \method{} & \textbf{27.3046} & \textbf{0.7690} & \textbf{0.1961} \\
    \bottomrule
  \end{tabular*}
\end{table}

\subsection{W4A4 Restoration Quality Evaluation}
\label{subsec:main_experimental_results}
\subsubsection{Natural-Image and Transformer Benchmarks}
\label{subsec:natural_image_evaluation}
We first evaluate W4A4 restoration quality on the 4-step residual ResShift/ImageNet and 100-step pixel-space SRDiff/DIV2K benchmarks (Table~\ref{tab:natural_image_w4a4_quality}), where \method{} ranks first in PSNR, SSIM, and LPIPS among all quantized methods. Compared to the best baseline PTQ4DM, it improves PSNR by $0.09$~dB and lowers LPIPS by $0.0269$ on ResShift, with larger gains of $1.16$~dB in PSNR and $0.1281$ in LPIPS on SRDiff. Comparing the two horizons shows how local quantization errors compound over longer schedules. On 4-step ResShift, PTQ4DM remains competitive at $22.7562$~dB, while Q-Diffusion and TFMQ-DM fall $6.68$ and $3.56$~dB below FP32. On 100-step SRDiff, all five local-reconstruction baselines suffer severe structural degradation, losing $0.11$--$0.43$ in SSIM and $0.20$--$0.52$ in LPIPS. This is because isolated layer or block matching ignores how per-step residuals propagate and couple across 100 reverse updates (Sect.~\ref{subsec:error_propagation_coupling}). By supervising the native reverse transition, \method{} matches the FP32 SSIM of $0.7690$ and slightly exceeds the $27.1453$~dB FP32 PSNR at $27.3046$~dB on SRDiff, with LPIPS far below all other baselines.

\begin{figure}[t]
\centering
\includegraphics[width=\columnwidth]{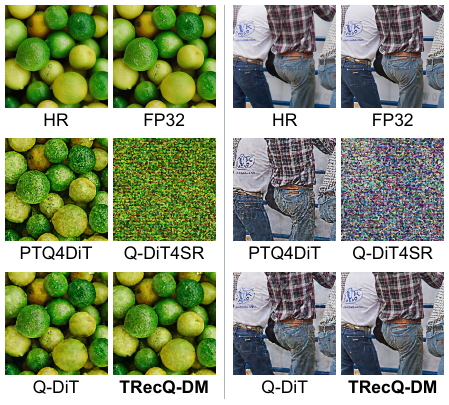}
\caption{Qualitative restorations from DiT4SR on DIV2K. HR is the ground truth and FP32 is the full-precision reconstruction}
\label{fig:dit4sr_visual}
\end{figure}
\begin{table}[t]
  \centering
  \caption{W4A4 restoration quality on DiT4SR/DIV2K. Bold and underlining mark the best and second-best quantized results}
  \label{tab:dit4sr_w4a4_quality}
  \begin{tabular*}{0.95\linewidth}{@{\extracolsep{\fill}}lrrr@{}}
    \toprule
    \thead{Method} & \thead{PSNR$\uparrow$} & \thead{SSIM$\uparrow$} & \thead{LPIPS$\downarrow$} \\
    \midrule
    FP32 & 21.8607 & 0.5936 & 0.2353 \\
    \midrule
    PTQ4DiT & 16.9379 & 0.3641 & 0.4390 \\
    Q-DiT4SR & 10.9782 & 0.0683 & 0.7547 \\
    Q-DiT & \underline{19.5827} & \underline{0.4759} & \underline{0.3534} \\
    \method{} & \textbf{19.8593} & \textbf{0.4929} & \textbf{0.3382} \\
    \bottomrule
  \end{tabular*}
\end{table}
\begin{table*}[t]
  \centering
  \tablebodyfont
  \setlength{\tabcolsep}{3pt}
  \caption{W4A4 restoration quality of three diffusion backbones on AID, UCMerced, and LoveDA. FP32 is the reference. Bold and underlining mark the best and second-best quantized results for each backbone and dataset}
  \label{tab:w4a4_three_backbone_quality}
  \begin{tabular*}{0.95\linewidth}{@{\extracolsep{\fill}}llrrrrrrrrr@{}}
    \toprule
    & & \multicolumn{3}{c}{AID} & \multicolumn{3}{c}{UCMerced} & \multicolumn{3}{c}{LoveDA} \\
    \cmidrule(lr){3-5}\cmidrule(lr){6-8}\cmidrule(lr){9-11}
    \thead{Model} & \thead{Method} & \thead{PSNR$\uparrow$} & \thead{SSIM$\uparrow$} & \thead{LPIPS$\downarrow$} & \thead{PSNR$\uparrow$} & \thead{SSIM$\uparrow$} & \thead{LPIPS$\downarrow$} & \thead{PSNR$\uparrow$} & \thead{SSIM$\uparrow$} & \thead{LPIPS$\downarrow$} \\
    \midrule
    \multirow{7}{*}{EDiffSR} & FP32 & 27.8228 & 0.7210 & 0.2984 & 32.6532 & 0.8683 & 0.1073 & 30.4144 & 0.7821 & 0.2321 \\
    \cmidrule(lr){2-11}
    & Q-Diffusion & 25.9538 & 0.5743 & 0.4412 & 29.9083 & 0.7534 & 0.3688 & 28.7361 & 0.6652 & 0.3646 \\
    & TFMQ-DM & \underline{27.4952} & \underline{0.6970} & 0.2873 & \underline{31.7880} & \underline{0.8344} & \underline{0.1692} & \underline{29.9594} & \underline{0.7519} & 0.2199 \\
    & PTQ4DM & 26.0968 & 0.5781 & 0.3904 & 29.2929 & 0.6952 & 0.3365 & 28.2190 & 0.6144 & 0.3341 \\
    & TCAQ-DM & 27.4699 & 0.6925 & \underline{0.2870} & 31.5981 & 0.8234 & 0.1930 & 29.7099 & 0.7339 & \underline{0.2177} \\
    & DMQ & 26.9782 & 0.6547 & 0.3460 & 30.9292 & 0.7908 & 0.2901 & 29.4881 & 0.7166 & 0.2644 \\
    & \method{} & \textbf{27.8563} & \textbf{0.7223} & \textbf{0.2771} & \textbf{32.7179} & \textbf{0.8683} & \textbf{0.1231} & \textbf{30.4681} & \textbf{0.7823} & \textbf{0.2057} \\
    \midrule
    \multirow{7}{*}{FastDiffSR} & FP32 & 28.0808 & 0.7431 & 0.2521 & 32.4148 & 0.8719 & 0.1180 & 30.6748 & 0.8007 & 0.2003 \\
    \cmidrule(lr){2-11}
    & Q-Diffusion & 23.2308 & 0.3654 & 0.6248 & 25.9016 & 0.4955 & 0.6102 & 27.7761 & 0.5886 & 0.4423 \\
    & TFMQ-DM & 26.7199 & 0.6454 & 0.3497 & 30.5319 & 0.7828 & 0.2151 & 29.5542 & 0.7307 & 0.2511 \\
    & PTQ4DM & \underline{27.4988} & \underline{0.7043} & 0.3092 & \underline{31.9617} & \underline{0.8512} & \underline{0.1371} & \underline{30.0595} & \underline{0.7666} & 0.2313 \\
    & TCAQ-DM & 27.1673 & 0.6800 & \underline{0.2997} & 30.8751 & 0.7997 & 0.1773 & 29.7795 & 0.7464 & \underline{0.2147} \\
    & DMQ & 22.3621 & 0.3176 & 0.5993 & 25.2056 & 0.4741 & 0.5728 & 22.2536 & 0.2604 & 0.6401 \\
    & \method{} & \textbf{28.0775} & \textbf{0.7406} & \textbf{0.2534} & \textbf{32.9371} & \textbf{0.8787} & \textbf{0.1049} & \textbf{30.6721} & \textbf{0.7963} & \textbf{0.2011} \\
    \midrule
    \multirow{7}{*}{E$^2$DiffSR} & FP32 & 27.8937 & 0.7211 & 0.1786 & 32.9187 & 0.8657 & 0.1117 & 30.2483 & 0.7618 & 0.1624 \\
    \cmidrule(lr){2-11}
    & Q-Diffusion & 15.2309 & 0.2942 & 0.7043 & 15.9636 & 0.3588 & 0.7830 & 15.8088 & 0.3000 & 0.7870 \\
    & TFMQ-DM & \underline{26.1518} & \underline{0.6596} & \underline{0.2266} & \underline{30.0590} & \underline{0.8040} & \underline{0.2780} & \underline{28.4664} & \underline{0.7057} & \underline{0.2605} \\
    & PTQ4DM & 19.4321 & 0.4160 & 0.5965 & 21.0447 & 0.5144 & 0.6881 & 19.2143 & 0.3769 & 0.7455 \\
    & TCAQ-DM & 24.2052 & 0.5903 & 0.3712 & 27.1306 & 0.7244 & 0.4592 & 26.6219 & 0.6462 & 0.4093 \\
    & DMQ & 17.9570 & 0.3323 & 0.6898 & 20.1310 & 0.4585 & 0.7483 & 18.5522 & 0.3267 & 0.8015 \\
    & \method{} & \textbf{27.8713} & \textbf{0.7197} & \textbf{0.1793} & \textbf{32.8840} & \textbf{0.8645} & \textbf{0.1125} & \textbf{30.2301} & \textbf{0.7609} & \textbf{0.1637} \\
    \bottomrule
  \end{tabular*}
\end{table*}
To verify that transition reconstruction extends beyond convolutional U-Nets to attention-heavy DiTs, we evaluate DiT4SR~\citep{duan2025dit4sr} on DIV2K (Table~\ref{tab:dit4sr_w4a4_quality}). \method{} ranks first on all three metrics at $19.8593$~dB PSNR, $0.4929$ SSIM, and $0.3382$ LPIPS, improving over the best DiT baseline Q-DiT by $0.28$~dB PSNR, $0.0170$ SSIM, and $0.0152$ LPIPS, and over PTQ4DiT by $2.92$~dB PSNR. Under this setting, Q-DiT4SR degrades to $10.9782$~dB due to its heavy reliance on high-precision branches~\citep{zhang2026qdit4sr}. Visual comparisons in Fig.~\ref{fig:dit4sr_visual} show similar trends (see Appendix~\ref{app:restoration_generation} for additional scenes). Q-DiT4SR degrades into unstructured color noise on both scenes, PTQ4DiT introduces noticeable granular high-frequency artifacts on the lime rinds (left) and denim and plaid fabrics (right), and Q-DiT softens the plaid stripes and blue lettering on the white shirt. \method{} restores clean fruit-skin texture, clear plaid patterns, and readable shirt markings close to the FP32 reference.
\subsubsection{Remote-Sensing Benchmarks}
\label{subsec:remote_sensing_evaluation}
\begin{figure*}[t]
\centering
\includegraphics[width=0.95\textwidth]{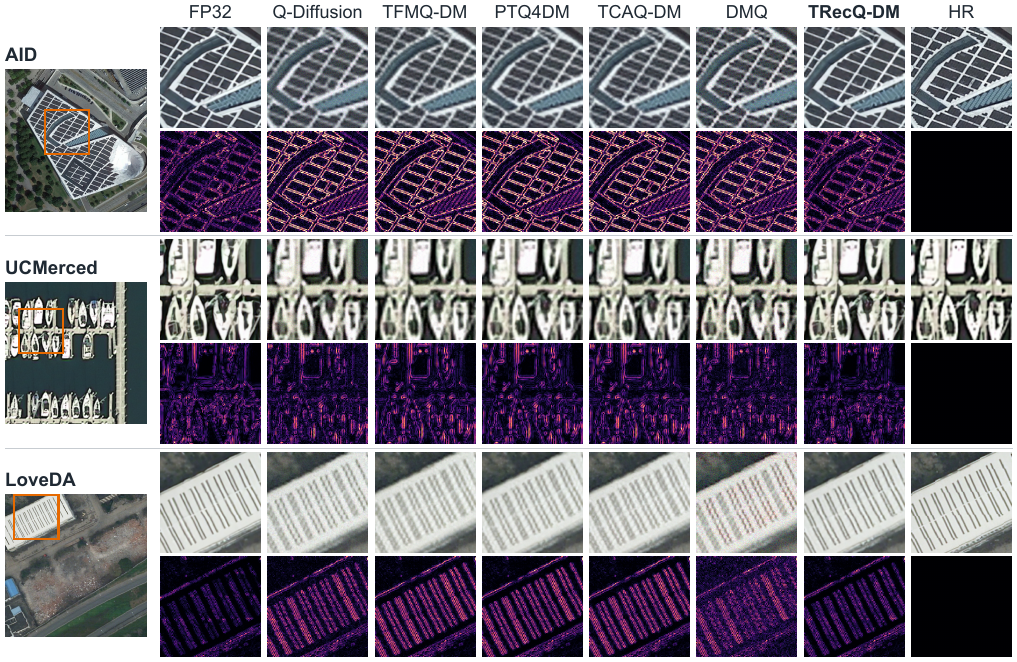}
\caption{Qualitative FastDiffSR restorations on AID, UCMerced, and LoveDA. The lower rows show edge-magnitude residual maps relative to HR}
\label{fig:qualitative_three_dataset}
\end{figure*}
On AID, UCMerced, and LoveDA, \method{} achieves the best PSNR, SSIM, and LPIPS in every backbone--dataset combination across the three heterogeneous remote-sensing backbones (Table~\ref{tab:w4a4_three_backbone_quality}), with an average PSNR gain of $1.14$~dB over the best baseline ranging from $0.36$~dB on EDiffSR/AID to $2.83$~dB on E$^2$DiffSR/UCMerced. Grouping the gains by sampling formulation shows a clear pattern. Averaged over the three datasets, the PSNR margin over the second-best method increases from $0.60$~dB on 100-step pixel-space EDiffSR to $0.72$~dB on 20-step residual-space FastDiffSR, and reaches $2.10$~dB on 4-step latent-space E$^2$DiffSR. On E$^2$DiffSR, local baselines such as Q-Diffusion, DMQ, and PTQ4DM fall $8.5$--$12.7$~dB below FP32, and even TFMQ-DM lags by $1.72$--$2.83$~dB and increases LPIPS by $0.05$--$0.17$. Since each of the four latent reverse steps takes a large state update that is subsequently amplified by the VAE decoder, uncoupled local errors distort the decoded image severely. DTR instead aligns the native latent next state under its sampler-induced metric $G_t$ (Sect.~\ref{subsec:error_propagation_coupling}). Across datasets, the largest PSNR gain occurs on UCMerced, reaching $0.93$, $0.98$, and $2.83$~dB for EDiffSR, FastDiffSR, and E$^2$DiffSR, respectively. On this benchmark, high-contrast geometric scenes and high FP32 fidelity of $32.4$--$32.9$~dB penalize structural quantization blur most heavily.

On several settings in Tables~\ref{tab:natural_image_w4a4_quality} and~\ref{tab:w4a4_three_backbone_quality}, \method{} slightly exceeds the FP32 reference in PSNR, which reflects two complementary effects. On stochastic or multi-precision settings such as SRDiff/DIV2K and higher-bit FastDiffSR (Appendix~\ref{app:multi_precision_results}), low-bit discretization dampens high-frequency sampling variance in favor of PSNR with a small LPIPS increase, consistent with the perception--distortion trade-off~\citep{blau2018perception}. On EDiffSR/AID, EDiffSR/LoveDA, and FastDiffSR/UCMerced, however, \method{} improves both PSNR and LPIPS slightly over FP32. Even with unlabeled low-resolution inputs alone, in-domain trajectory calibration can adapt quantization ranges more tightly to a target scene distribution when pretrained backbones were trained on broader datasets~\citep{tang2024pcr,williams2024calibration}.
\subsubsection{Qualitative Evaluation}
\label{subsec:qualitative_evaluation}
\begin{figure*}[t]
\centering
\includegraphics[width=0.84\textwidth]{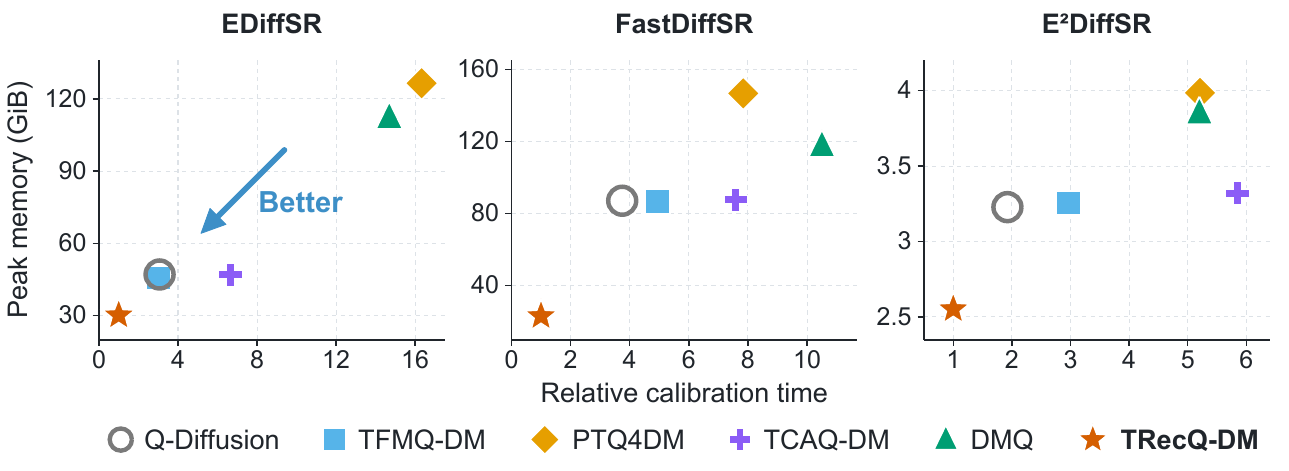}
\caption{Calibration time and peak memory. Calibration time is normalized to \method{} for each backbone}
\label{fig:calibration_resource_pareto}
\end{figure*}
To inspect fine geometric continuity and background fidelity, we compare FastDiffSR restorations and their edge-magnitude residual maps on AID, UCMerced, and LoveDA (Fig.~\ref{fig:qualitative_three_dataset}). In the AID building scene (top), the magnified region contains a curved roof arch intersecting a regular rectangular panel grid and a glass skylight. All five baselines blur the narrow white mullions between panels and produce bright orange residual ridges along every panel boundary, with Q-Diffusion and DMQ additionally injecting visible grain across the flat roof surfaces. In the UCMerced harbor scene (middle), Q-Diffusion and DMQ introduce speckled noise over the dark water background and soften the moored boat hulls. TFMQ-DM, PTQ4DM, and TCAQ-DM blur the pier edges and leave strong hull-contour residuals. The difference is clearest on the LoveDA industrial roof (bottom), where closely spaced parallel vent stripes reveal structural distortion. DMQ suffers severe reddish-green chromatic fringing and widespread background grain, and Q-Diffusion, TFMQ-DM, PTQ4DM, and TCAQ-DM smear the parallel stripes into fuzzy broken bands with high-magnitude double-line residuals. On all three scenes, \method{} restores continuous roof mullions, clear vessel outlines over clean harbor water, and distinct parallel roof stripes without color bleeding, keeping edge residuals close to FP32 as reflected in Table~\ref{tab:w4a4_three_backbone_quality}.
\subsection{Calibration Efficiency and Native INT4 Deployment}
\label{subsec:efficiency_deployment_ablation}
\runin{Calibration time and peak memory.}
Because DTR supervises the native reverse transition in a single quantized forward pass per update rather than caching intermediate feature maps and solving dozens of blocks sequentially (Sect.~\ref{subsec:dtr}), \method{} achieves the shortest calibration wall time among all six PTQ methods on EDiffSR, FastDiffSR, and E$^2$DiffSR (Fig.~\ref{fig:calibration_resource_pareto}). Compared to the fastest baseline on each backbone, it accelerates calibration by $3.02\times$, $3.75\times$, and $1.92\times$ on EDiffSR, FastDiffSR, and E$^2$DiffSR, respectively, and runs up to $16.32\times$ faster than the slowest baseline on EDiffSR.

Peak memory is measured simultaneously as the sum of host RAM and GPU memory at each sampling instant. \method{} records the lowest peak memory on all three backbones, reducing it by $34.0\%$, $73.4\%$, and $20.9\%$ on EDiffSR, FastDiffSR, and E$^2$DiffSR, respectively, compared with the most memory-efficient baseline on each backbone. This is because eliminating per-boundary feature caches outweighs the backward-pass memory of joint optimization. On all three backbones, \method{} achieves both the shortest calibration time and the lowest peak memory among all compared methods.
\runin{Native INT4 deployment.}
\begin{table*}[t]
  \centering
  \tablebodyfont
  \setlength{\tabcolsep}{2.5pt}
  \caption{Native INT4 deployment on three backbones on AID. Storage and compression relative to FP32 are reported for the whole model and denoiser, in that order. Denoiser latency and pipeline wall time are each followed by the speedup over FP32}
  \label{tab:native_w4a4_deployment}
  \begin{tabular*}{0.95\linewidth}{@{\extracolsep{\fill}}llrrrrrrr@{}}
    \toprule
    \thead{Backbone} & \thead{Method} & \thead{PSNR$\uparrow$} & \thead{SSIM$\uparrow$} & \thead{LPIPS$\downarrow$} & \thead{Storage (MiB)} & \thead{Compression} & \thead{Latency (ms)} & \thead{Wall time (s)} \\
    \midrule
    EDiffSR & FP32 & 27.8228 & 0.7210 & 0.2984 & 77.83/77.83 & 1.00$\times$/1.00$\times$ & 135.78/1.00$\times$ & 13.777/1.00$\times$ \\
    \cmidrule(lr){2-9}
    & \method{} & 27.6205 & 0.7100 & 0.2788 & 12.54/12.54 & 6.21$\times$/6.21$\times$ & 37.23/3.65$\times$ & 3.640/3.79$\times$ \\
    \midrule
    FastDiffSR & FP32 & 28.0808 & 0.7431 & 0.2521 & 90.80/90.80 & 1.00$\times$/1.00$\times$ & 78.03/1.00$\times$ & 1.574/1.00$\times$ \\
    \cmidrule(lr){2-9}
    & \method{} & 28.0117 & 0.7364 & 0.2510 & 14.02/14.02 & 6.48$\times$/6.48$\times$ & 17.15/4.55$\times$ & 0.337/4.68$\times$ \\
    \midrule
    E$^2$DiffSR & FP32 & 27.8937 & 0.7211 & 0.1786 & 142.42/70.09 & 1.00$\times$/1.00$\times$ & 12.07/1.00$\times$ & 0.123/1.00$\times$ \\
    \cmidrule(lr){2-9}
    & \method{} & 27.7479 & 0.7152 & 0.1786 & 83.66/11.33 & 1.70$\times$/6.19$\times$ & 4.14/2.91$\times$ & 0.066/1.85$\times$ \\
    \bottomrule
  \end{tabular*}
\end{table*}
We deploy our W4A4 quantized models with native INT4 execution for both weights and activations. Aligned shapes execute on Tensor Core kernels with INT32 dot-product accumulation. To support per-input-channel activation scales across timestep groups, these kernels use load-time weight folding or sorted channel subgrouping with output rescaling and zero-point correction. The remaining shapes run on custom INT4 CUDA kernels that use per-input-channel scales and merge scaled integer products in FP32. Evaluated against FP32 on AID at batch size one on an NVIDIA RTX A6000 GPU (Table~\ref{tab:native_w4a4_deployment}), native INT4 deployment lowers denoiser latency from $135.78$, $78.03$, and $12.07$~ms to $37.23$, $17.15$, and $4.14$~ms on EDiffSR, FastDiffSR, and E$^2$DiffSR. These reductions yield $3.65\times$, $4.55\times$, and $2.91\times$ denoiser speedups and $3.79\times$, $4.68\times$, and $1.85\times$ end-to-end speedups, respectively. Denoiser storage shrinks by $6.21\times$, $6.48\times$, and $6.19\times$. On E$^2$DiffSR, whole-model compression is $1.70\times$ and end-to-end speedup is $1.85\times$, due to the full-precision VAE encoder and decoder, which occupy $72.33$ of the $142.42$~MiB model and contribute a fixed share of the 4-step latency. On all three backbones, native INT4 execution stays within $0.24$~dB in PSNR and $0.0024$ in LPIPS of the W4A4 results in Table~\ref{tab:w4a4_three_backbone_quality}.
\subsection{Ablation Study}
\label{subsec:ablation_study}
\begin{table}[t]
  \centering
  \setlength{\tabcolsep}{3.3pt}
  \caption{W4A4 ablations on three backbones on AID. Bold and underlining mark the best and second-best results within each backbone}
  \label{tab:ablation}
  \begin{tabular*}{0.95\linewidth}{@{\extracolsep{\fill}}clrrr@{}}
    \toprule
    \thead{Backbone} & \thead{Variant} & \thead{PSNR$\uparrow$} & \thead{SSIM$\uparrow$} & \thead{LPIPS$\downarrow$} \\
    \midrule
    \multirow{3}{*}{EDiffSR} & w/o DTR & \underline{27.7688} & \underline{0.7133} & \underline{0.2970} \\
    & w/o TQS & 27.0143 & 0.6121 & 0.4363 \\
    & \method{} & \textbf{27.8563} & \textbf{0.7223} & \textbf{0.2771} \\
    \midrule
    \multirow{3}{*}{FastDiffSR} & w/o DTR & \underline{27.5040} & \underline{0.7285} & \underline{0.2642} \\
    & w/o TQS & 14.2097 & 0.0665 & 1.1854 \\
    & \method{} & \textbf{28.0775} & \textbf{0.7406} & \textbf{0.2534} \\
    \midrule
    \multirow{3}{*}{E$^2$DiffSR} & w/o DTR & \underline{27.8655} & \underline{0.7196} & \underline{0.1798} \\
    & w/o TQS & 10.0373 & 0.0586 & 0.9854 \\
    & \method{} & \textbf{27.8713} & \textbf{0.7197} & \textbf{0.1793} \\
    \bottomrule
  \end{tabular*}
\end{table}
We evaluate the impact of DTR and TQS through module ablations on AID (Table~\ref{tab:ablation}) and the step-wise transition-risk decomposition in Fig.~\ref{fig:cross-term-ledger} (Sect.~\ref{subsec:empirical_transition}), which further separates TQS initialization from joint optimization. In Table~\ref{tab:ablation}, \emph{w/o DTR} uses the TQS solver but replaces DTR with local intermediate-feature reconstruction. Conversely, \emph{w/o TQS} replaces TQS with per-tensor min--max affine quantization.

\runin{Ablation on DTR and TQS.}
TQS and DTR address distinct bottlenecks whose impact depends on each backbone's state space and horizon (Table~\ref{tab:ablation}). Under \emph{w/o TQS}, per-tensor min--max grids expose all channels and timesteps to outliers and range shifts, compressing typical activations into a few 4-bit levels. On 100-step pixel-space EDiffSR, small image-space updates keep the trajectory stable, so coarse discretization blurs texture rather than collapsing. By contrast, 20-step residual FastDiffSR and 4-step latent E$^2$DiffSR rely on fewer, larger updates over high-dynamic-range features, and latent distortion in E$^2$DiffSR is further amplified by the VAE decoder. Without TQS scaling and path-aware initialization, clipping error drives both trajectories to collapse.

Once TQS stabilizes operator ranges, local supervision under \emph{w/o DTR} still lags \method{} on all three backbones because separable objectives ignore cross-site interactions through downstream layers and the sampler (Sect.~\ref{subsec:error_propagation_coupling}). FastDiffSR gains the most, rising $0.57$~dB in PSNR alongside SSIM and LPIPS gains, because its 20 residual updates add uncoupled errors directly onto the output without pixel-space averaging or a VAE decoder. On 100-step EDiffSR, TQS already brings coarse pixel accuracy near FP32, so DTR mainly curbs high-frequency drift over 100 steps, reducing LPIPS by $0.0199$ and raising SSIM by $0.0090$. On 4-step E$^2$DiffSR, the short horizon limits accumulation and the full-precision VAE absorbs minor latent noise, so \emph{w/o DTR} already reaches within $0.03$~dB of FP32, but DTR still leads on every metric.

\runin{Initialization and joint optimization.}
Comparing \emph{initialization only} with \method{} on EDiffSR separates TQS initialization from joint optimization (Fig.~\ref{fig:cross-term-ledger}). Static initialization ignores how downstream layers and the sampler combine per-site errors, leaving a large single-site error sum and a terminal risk surge (Fig.~\ref{fig:cross-term-ledger}c--d). Joint optimization under DTR lowers mean transition risk by $89.3\%$ (Fig.~\ref{fig:cross-term-ledger}a--b) by shrinking single-site perturbations and coordinating depth-wise cancellation. Earlier sites tolerate slightly higher prefix error so downstream operators cancel it before the denoiser output, which removes the terminal risk spike of \emph{initialization only} and local reconstruction (Fig.~\ref{fig:cross-term-ledger}d). Multi-precision results down to W2A2 (Appendix~\ref{app:multi_precision_results} and Appendix~\ref{app:w2a2_extreme_low_bit}) confirm that cross-site coordination matters most at 4-bit activations and below, where coarse grids make error coupling dominant.
\subsection{Downstream Segmentation and Stable Diffusion Evaluation}
\label{subsec:downstream_and_transfer}
\begin{table}[t]
  \centering
  \caption{PSPNet-R50 segmentation on LoveDA. Bold and underlining mark the best and second-best W4A4 results for each backbone}
  \label{tab:loveda_PSPNet-R50}
  \begin{tabular*}{0.95\linewidth}{@{\extracolsep{\fill}}llrr@{}}
    \toprule
    \thead{Backbone} & \thead{Method} & \thead{mIoU$\uparrow$} & \thead{OA$\uparrow$} \\
    \midrule
    HR reference & HR & 0.9476 & 0.9725 \\
    \midrule
    EDiffSR & FP32 & 0.8539 & 0.9204 \\
    \cmidrule(lr){2-4}
    & Q-Diffusion & 0.3673 & 0.5531 \\
    & TFMQ-DM & \underline{0.7449} & \underline{0.8580} \\
    & PTQ4DM & 0.2016 & 0.3332 \\
    & TCAQ-DM & 0.6293 & 0.7825 \\
    & DMQ & 0.5200 & 0.7045 \\
    & \method{} & \textbf{0.8344} & \textbf{0.9099} \\
    \midrule
    FastDiffSR & FP32 & 0.8608 & 0.9244 \\
    \cmidrule(lr){2-4}
    & Q-Diffusion & 0.2266 & 0.3806 \\
    & TFMQ-DM & 0.6731 & 0.8157 \\
    & PTQ4DM & \underline{0.8280} & \underline{0.9054} \\
    & TCAQ-DM & 0.8026 & 0.8926 \\
    & DMQ & 0.0818 & 0.1765 \\
    & \method{} & \textbf{0.8727} & \textbf{0.9296} \\
    \midrule
    E$^2$DiffSR & FP32 & 0.8269 & 0.9056 \\
    \cmidrule(lr){2-4}
    & Q-Diffusion & 0.0669 & 0.2462 \\
    & TFMQ-DM & \underline{0.5272} & \underline{0.7004} \\
    & PTQ4DM & 0.0452 & 0.1668 \\
    & TCAQ-DM & 0.2881 & 0.5103 \\
    & DMQ & 0.0312 & 0.1409 \\
    & \method{} & \textbf{0.8230} & \textbf{0.9032} \\
    \bottomrule
  \end{tabular*}
\end{table}
\runin{Downstream semantic segmentation.}
Quantized restorations with similar pixel-level scores can still differ markedly in whether they preserve the fine semantic boundaries needed for downstream scene parsing. We therefore feed LoveDA~\citep{wang2021loveda} images restored by the FP32 and W4A4 variants of EDiffSR, FastDiffSR, and E$^2$DiffSR into the same pretrained PSPNet-R50 segmentation model~\citep{zhao2017pspnet} (Table~\ref{tab:loveda_PSPNet-R50}). On all three backbones, \method{} achieves the highest mIoU and OA among all W4A4 methods, surpassing the best baseline by $4.47$ to $29.58$ percentage points in mIoU and by $2.42$ to $20.28$ percentage points in OA. Downstream segmentation amplifies restoration-level quantization discrepancies. On E$^2$DiffSR/LoveDA, a $1.76$~dB PSNR advantage over TFMQ-DM (Table~\ref{tab:w4a4_three_backbone_quality}) expands into a $29.58$-point mIoU gap from $0.5272$ to $0.8230$ and a $20.28$-point OA gap from $0.7004$ to $0.9032$, with Q-Diffusion, PTQ4DM, and DMQ falling below $0.07$ mIoU. On FastDiffSR, \method{} slightly exceeds FP32, reaching $0.8727$ mIoU and $0.9296$ OA compared with $0.8608$ and $0.9244$ for FP32. Qualitative masks and pixel-wise error maps in Appendix~\ref{app:loveda_segmentation} (Figs.~\ref{fig:loveda_masks} and~\ref{fig:loveda_errors}) show that other baselines misclassify large rural and urban blocks into false building or farmland labels on E$^2$DiffSR and FastDiffSR. \method{} recovers small water ponds and clear building boundaries close to FP32.
\begin{table}[t]
  \centering
  \setlength{\tabcolsep}{1.6pt}
  \caption{Quantization results on Stable Diffusion v1.4. Bold and underlining mark the best and second-best quantized results at each bit-width}
  \label{tab:sd_transfer}
  \begin{tabular*}{0.95\linewidth}{@{\extracolsep{\fill}}lrrrrr@{}}
    \toprule
    \thead{Method} & \thead{IS$\uparrow$} & \thead{FID$\downarrow$} & \thead{LPIPS$\downarrow$} & \thead{SSIM$\uparrow$} & \thead{PSNR$\uparrow$} \\
    \midrule
    FP32 & 36.774 & 66.012 & --- & --- & --- \\
    \midrule
    \multicolumn{6}{@{}l}{\textbf{W4A8}} \\
    DMQ & \textbf{37.414} & 65.888 & \textbf{0.2956} & \textbf{0.6491} & \textbf{17.6553} \\
    TFMQ-DM & \underline{36.575} & 65.470 & 0.3972 & 0.5534 & 16.0976 \\
    SVDQuant & 34.939 & \underline{65.029} & \underline{0.3624} & \underline{0.5878} & \underline{16.3827} \\
    \addlinespace[1pt]
    \method{} & 34.503 & \textbf{64.910} & 0.4780 & 0.4997 & 14.3641 \\
    \midrule
    \multicolumn{6}{@{}l}{\textbf{W4A6}} \\
    DMQ & \underline{36.888} & 67.503 & \underline{0.4022} & \underline{0.5402} & \textbf{16.1731} \\
    TFMQ-DM & 14.250 & 179.895 & 0.6961 & 0.3349 & 12.4326 \\
    SVDQuant & \textbf{38.881} & \textbf{64.401} & \textbf{0.3728} & \textbf{0.5705} & \underline{16.1427} \\
    \addlinespace[1pt]
    \method{} & 31.971 & \underline{66.401} & 0.4911 & 0.4866 & 14.3915 \\
    \midrule
    \multicolumn{6}{@{}l}{\textbf{W4A4}} \\
    DMQ & 3.538 & 295.018 & 0.7613 & 0.3092 & 13.0197 \\
    TFMQ-DM & 1.253 & 430.866 & 0.8803 & 0.1121 & 7.6302 \\
    SVDQuant & \underline{25.844} & \underline{90.407} & \underline{0.5624} & \underline{0.3856} & \underline{13.9737} \\
    \addlinespace[1pt]
    \method{} & \textbf{28.140} & \textbf{68.296} & \textbf{0.5164} & \textbf{0.4637} & \textbf{14.0290} \\
    \bottomrule
  \end{tabular*}
\end{table}
\runin{Evaluation on Stable Diffusion v1.4.}
We also quantize Stable Diffusion v1.4~\citep{rombach2022ldm} and evaluate on $1{,}000$ MS-COCO prompts~\citep{lin2014coco} to examine a large-scale latent text-to-image denoiser. Following \citet{lee2025dmq}, quantization covers 256 affine operators, keeping semantic input/output layers, the text encoder, and the VAE in full precision. All methods use identical prompts, initial noise, and 50-step DDIM~\citep{song2021ddim} sampling ($\eta=0$, classifier-free guidance scale $7.5$, $512\times512$ resolution) under shared configuration rules across W4A8, W4A6, and W4A4 with per-output-channel 4-bit weight grids. We compare against DMQ, TFMQ-DM, and SVDQuant~\citep{li2025svdquant}, reporting IS and FID against real COCO images together with LPIPS, SSIM, and PSNR against paired FP32 outputs.

As activation precision decreases from 8 bits to 4 bits with 4-bit weights, Stable Diffusion v1.4 follows the same trend observed in Appendix~\ref{app:multi_precision_results} (Table~\ref{tab:sd_transfer}). At W4A8 and W4A6, where activation quantization error is small, DMQ and SVDQuant achieve higher IS and paired similarity. Applying the same joint optimization schedule under a guidance scale of $7.5$ can introduce slight trajectory drift compared to paired FP32 samples. Despite this drift, \method{} achieves the lowest real-image FID of $64.910$ at W4A8 and the second-best value of $66.401$ at W4A6. At W4A4, however, local baselines degrade severely. From W4A8 to W4A4, FID jumps from $65.888$ to $295.018$ for DMQ and from $65.470$ to $430.866$ for TFMQ-DM, and rises from $65.029$ to $90.407$ for SVDQuant. Over the same range, \method{} increases only slightly from $64.910$ to $68.296$. At W4A4, \method{} outperforms all three baselines on every metric. Compared with SVDQuant, IS rises from $25.844$ to $28.140$, FID drops by $22.11$, and LPIPS decreases by $0.0460$. Qualitative W4A4 generations illustrate this gap (see Appendix~\ref{app:restoration_generation}). TFMQ-DM outputs colored noise, DMQ produces blurry unrecognizable textures, and SVDQuant loses color and distorts facial features on portrait prompts. By contrast, \method{} preserves intact foreground shapes and color fidelity close to the FP32 samples.

\section{Discussion and Limitations}
\label{sec:discussion}

\subsection{Discussion}
\label{subsec:discussion}
Our results suggest that diffusion PTQ is limited less by the capacity of low-bit quantizers than by supervising isolated internal boundaries. Through transition reconstruction, \method{} aligns calibration directly with the native reverse step instead of manually chosen intermediate targets. This shift improves restoration quality while lowering calibration cost across backbones.

From Tables~\ref{tab:natural_image_w4a4_quality} and~\ref{tab:w4a4_three_backbone_quality}, we observe that the advantages of the baselines vary across backbones. On the 100-step EDiffSR, both TFMQ-DM and TCAQ-DM achieve higher PSNR than PTQ4DM. On the 4-step ResShift, PTQ4DM achieves the highest PSNR among the compared baselines. On E$^2$DiffSR, which also runs 4 steps, TFMQ-DM is the best PSNR baseline, while PTQ4DM leads on both the 20-step FastDiffSR and the 100-step SRDiff. Thus, step count alone cannot explain the method ranking.

We attribute this variation to how strongly different backbones respond to temporal-feature perturbations, channel-range shifts, and propagated quantization error. TFMQ-DM focuses on maintaining temporal features, and TCAQ-DM on balancing timestep and channel ranges~\citep{huang2024tfmqdm,huang2025tcaqdm}. Since each heuristic targets one error source, its gains tend to vary with the backbone design and sampling formulation. Instead, we apply one transition reconstruction criterion over the evaluated sampling schedules and state spaces. Our framework achieves the best quantized restoration quality on all twelve backbone--dataset groups across six U-Net and DiT models.
\subsection{Limitations}
\label{subsec:limitations}
In our current implementation, joint optimization backpropagates through the full denoiser and holds the trainable quantization states of all eligible operators in GPU memory simultaneously. This enlarges the active GPU working set compared to sequential layer- or block-wise solving. During calibration, however, eliminating per-boundary reference feature caching more than offsets this overhead in combined host and GPU memory, giving \method{} both the shortest calibration time and the lowest peak memory on all three evaluated backbones (Sect.~\ref{subsec:efficiency_deployment_ablation}). Nevertheless, peak GPU memory remains a practical constraint when scaling joint optimization to larger models.

In our cross-model multi-precision experiments (Table~\ref{tab:sd_transfer} and Appendix~\ref{app:multi_precision_results}), the advantages of \method{} are largest at low bit-widths such as W4A4. At higher precisions (e.g., W8A8 and W6A8), discretization errors are already small, so margins over local baselines are narrower and the same joint-solving schedule can be overly aggressive. Addressing these two issues will require precision-adaptive schedules at higher bit-widths and memory-efficient optimization for larger models.

\section{Conclusion}
\label{sec:conclusion}
In this work, we addressed the misalignment between local reconstruction and actual multi-step reverse generation in diffusion PTQ. Through transition risk decomposition and empirical trajectory analysis, we showed that local quantization residuals propagate through downstream computation and the native sampler. These propagated residuals create cross-site interactions that isolated layer- or block-wise objectives cannot capture. We therefore introduced \method{} to align calibration with inference, where DTR reconstructs the model-native reverse transition under synchronized inputs. Under this shared objective, TQS combines equivalent channel scaling, quantization-path-aware initialization, and joint optimization over all eligible denoiser operators. Across six U-Net and DiT backbones on natural-image and remote-sensing restoration benchmarks, \method{} achieves the best W4A4 quality and downstream segmentation accuracy. It also transfers well to W4A4 Stable Diffusion v1.4. By eliminating per-boundary feature caching and repeated local solving, \method{} achieves both the shortest calibration time and the lowest peak memory on all three evaluated backbones. The quantized models can be deployed with native INT4 kernels, reducing both latency and storage. Future work will explore memory-efficient optimization to scale transition reconstruction to larger image and video diffusion models.
\appendix
\section{Supporting Analysis and Proofs}
\label{app:analysis}
\subsection{Conditional Kernel Interpretation}
The native update in Eq.~\eqref{eq:native_update} induces a conditional Markov kernel $\mathsf K_t^\theta(\mathrm dx'\mid x,c)$, which describes the distribution of the next state given the current state $x$ and condition $c$. Replacing $\mathcal D_\theta$ with $\widehat{\mathcal D}_\Theta$ defines the quantized kernel $\widehat{\mathsf K}_t^\Theta$ under the same native sampling rule.
Let $W_{2,t}$ denote the 2-Wasserstein distance induced by the normalized state norm. The shared innovation in Eq.~\eqref{eq:synchronous_states} gives a valid coupling, so
\begin{equation}
  \begin{aligned}
  &W_{2,t-1}^2\bigl(\mathsf K_t^\theta(\cdot\mid x,c),
  \widehat{\mathsf K}_{t}^{\Theta}(\cdot\mid x,c)\bigr)\\
  &\qquad \le r_t(x,c;\Theta).
  \end{aligned}
  \label{eq:transition_w2_upper}
\end{equation}
Equality holds when the two transitions share the same additive random part and differ only in their conditional centers.
\subsection{Exact Hybrid-Path Decomposition}
\label{subsec:exact_hybrid_decomposition}
A conditional kernel is a distribution object, whereas quantization optimization needs a sampleable comparison path. Write the full-precision denoiser as $\mathcal D_\theta=f_K\circ\cdots\circ f_1$ over $K$ reconstruction units, with quantized units $\widehat f_k$. Skip connections and branches are represented in an augmented execution state, while time, condition, and other fixed inputs are absorbed into the initial state $u_{t,0}$. Let $F_{>k}=f_K\circ\cdots\circ f_{k+1}$ and $\widehat F_{\le k}=\widehat f_k\circ\cdots\circ\widehat f_1$, and define the complete one-step hybrid map
\begin{equation}
  \mathcal H_{t,k}(x,c,\zeta)
  =\Phi_t\!\Bigl(x,c,(F_{>k}\circ\widehat F_{\le k})(u_{t,0}),\zeta\Bigr),
  \label{eq:hybrid_onestep_map}
\end{equation}
with $\mathcal H_{t,0}=U_t$ and $\mathcal H_{t,K}=V_t$. Setting $\Delta_{t,k}=\mathcal H_{t,k}-\mathcal H_{t,k-1}$ yields the pointwise identity
\begin{equation}
  V_t-U_t=\sum_{k=1}^{K}\Delta_{t,k}.
  \label{eq:hybrid_telescoping}
\end{equation}
Substituting Eq.~\eqref{eq:hybrid_telescoping} into Eq.~\eqref{eq:local_transition_risk} gives the exact decomposition in Eq.~\eqref{eq:exact_interactions}.
\subsection{Sampler-Induced Local Geometry}
\label{app:local_geometry}
To see how the sampling rule propagates quantization error, let $y_t^\theta=\mathcal D_\theta(x,c,t)\in\mathbb R^{d_y}$ and let $\delta y_t=\widehat{\mathcal D}_\Theta(x,c,t)-\mathcal D_\theta(x,c,t)$ be the denoiser-output perturbation produced by the quantized computation. Regard the sampler at $(x,c)$ as the map $\Psi_t:\mathbb R^{d_y}\to L^2(\nu_t;\mathbb R^{m_{t-1}})$, $y\mapsto\Phi_t(x,c,y,\cdot)$, and suppose $\Psi_t$ is Fr\'echet differentiable at $y_t^\theta$ with derivative represented by $J_t\in L^2(\nu_t;\mathbb R^{m_{t-1}\times d_y})$. Then
\begin{equation}
  \begin{aligned}
  V_t-U_t&=J_t\,\delta y_t+R_t(\delta y_t),\\
  \mathbb E_\zeta\|R_t(h)\|_2^2&=o(\|h\|_2^2),
  \end{aligned}
  \label{eq:local_linearization}
\end{equation}
and hence
\begin{equation}
  \begin{aligned}
  r_t(x,c;\Theta)
  &=\delta y_t^\top G_t(x,c)\,\delta y_t
  +o(\|\delta y_t\|_2^2),\\
  G_t&=\frac{1}{m_{t-1}}\mathbb E_\zeta[J_t^\top J_t]\succeq0.
  \end{aligned}
  \label{eq:sampler_induced_metric}
\end{equation}
$G_t$ defines a positive-semidefinite local quadratic form on the denoiser-output space and varies with the state, condition, and timestep. The squared Euclidean loss assigns equal weight to all directions in the denoiser output. In the quadratic expansion of the DTR objective, $G_t$ weights each direction according to its effect on the next state.

To make this geometry concrete, consider an affine native reverse-transition map,
\begin{equation}
  x_{t-1}=A_t x_t+B_t y_t+b_t(c)+\Gamma_t\zeta_t,
  \label{eq:affine_sampler}
\end{equation}
for which the local characterization becomes exact:
\begin{equation}
  \begin{aligned}
  V_t-U_t&=B_t\,\delta y_t,\\
  r_t(x,c;\Theta)
  &=\frac{1}{m_{t-1}}
    \delta y_t^\top B_t^\top B_t\,\delta y_t.
  \end{aligned}
  \label{eq:affine_sampler_residual}
\end{equation}
When $B_t^\top B_t=\gamma_t I$, the transition risk reduces to $(\gamma_t/m_{t-1})\|\delta y_t\|_2^2$. At a given timestep, it therefore depends only on the magnitude of the output perturbation.

Beyond affine forms, Eq.~\eqref{eq:sampler_induced_metric} characterizes the local geometry wherever the reverse-transition map is differentiable. DTR itself remains defined by the synchronized next-state discrepancy and therefore captures the actual effect of nonlinear operations such as clipping and projection. Together, these cases establish DTR as a unified reconstruction objective across native reverse-transition forms.
Let $\mathcal E\subseteq\{1,\dots,K\}$ denote the ordered index set of quantization sites among the reconstruction units. For each $g\in\mathcal E$, let $e_g$ denote the local perturbation introduced at the output of site $g$ around the full-precision execution, and let $P_{t,g}$ be the Jacobian that propagates this perturbation to the denoiser output. With $e=(e_g)_{g\in\mathcal E}$ and $\|e\|_2^2=\sum_{g\in\mathcal E}\|e_g\|_2^2$, the first-order output perturbation is
\begin{equation}
  \delta y_t
  =
  \sum_{g\in\mathcal E}P_{t,g}e_g
  +o(\|e\|_2).
  \label{eq:sitewise_output_expansion}
\end{equation}
Substituting Eq.~\eqref{eq:sitewise_output_expansion} into Eq.~\eqref{eq:sampler_induced_metric} gives the quadratic term
\begin{equation}
  \begin{aligned}
  r_t^{(2)}(e)
  &=\sum_{g\in\mathcal E} e_g^\top H_{t,gg}e_g
  +2\sum_{g<h}e_g^\top H_{t,gh}e_h,\\
  H_{t,gh}&=P_{t,g}^\top G_t P_{t,h}.
  \end{aligned}
  \label{eq:mixed_hessian}
\end{equation}
Under the isotropic affine condition $B_t^\top B_t=\gamma_t I$, these blocks simplify to $H_{t,gh}=\frac{\gamma_t}{m_{t-1}}P_{t,g}^\top P_{t,h}$, so the cross-site blocks remain nonzero whenever $\gamma_t>0$ and $P_{t,g}^\top P_{t,h}\neq0$.
The cross-site terms in Eq.~\eqref{eq:mixed_hessian} capture interactions between perturbations propagated from different quantization sites to the next state. Local reconstruction assigns a separate feature-matching objective to each unit. Each objective evaluates its own unit's output discrepancy, so their sum does not explicitly include these cross-site terms. We express these independent local objectives as a separable reconstruction surrogate to characterize the limitations of independent feature matching in constraining the next-state discrepancy. With $\ell_g(e_g)$ denoting the local penalty on the output perturbation at site $g$, the surrogate is
\begin{equation}
  \mathcal L_{\mathrm{sep}}(e)
  = \sum_{g\in\mathcal E}\ell_g(e_g),
  \label{eq:separable_surrogate}
\end{equation}
where each $\ell_g$ depends only on $e_g$ and is twice continuously differentiable near $e_g=0$. The reference point $e=0$ corresponds to the full-precision execution.
\begin{proposition}\label{prop:separable_limitation}
If $H_{t,gh}\neq0$ for some distinct $g,h\in\mathcal E$, then no separable surrogate of the above form can coincide with $r_t^{(2)}$ throughout a neighborhood of $e=0$.
\end{proposition}

\begin{proof}
Fix distinct $g,h$ with $H_{t,gh}\ne0$ and set all other perturbations to zero. Since $H_{t,hg}=H_{t,gh}^{\top}$, Eq.~\eqref{eq:mixed_hessian} reduces to
\[
  \begin{aligned}
    r_t^{(2)}(e)
      &=e_g^\top H_{t,gg}e_g+2e_g^\top H_{t,gh}e_h\\
      &\quad+e_h^\top H_{t,hh}e_h.
  \end{aligned}
\]
Suppose $\mathcal L_{\mathrm{sep}}=r_t^{(2)}$ in a neighborhood of the origin. Only $\ell_g(e_g)$ in Eq.~\eqref{eq:separable_surrogate} depends on $e_g$. Differentiating the equality with respect to $e_g$ and using $H_{t,gg}=H_{t,gg}^{\top}$ gives
\[
  \nabla\ell_g(e_g)=2H_{t,gg}e_g+2H_{t,gh}e_h.
\]
The left-hand side is independent of $e_h$. Differentiating with respect to $e_h$ therefore gives $0=2H_{t,gh}$, contradicting the choice of $g,h$.
\end{proof}

The proposition identifies a limitation of local reconstruction objectives when cross-site interactions are present. Even if each local penalty accounts for the effect of its own perturbation after propagation, summing these penalties cannot recover the cross-site terms in Eq.~\eqref{eq:mixed_hessian}. This means that improving local feature matching alone does not resolve the mismatch between local objectives and the transition risk. In contrast, DTR incorporates these cross-site interactions into the reconstruction objective.

\subsection{Finite-Horizon Distribution Stability}
\label{subsec:finite_horizon_stability}

The reconstruction objective averages a one-step quantity, so bounding the sampled output requires tracking how the per-step mismatches accumulate along the reverse trajectory. Under shared conditions, initial states, and innovations $\zeta_t\sim\nu_t$, the full-precision and quantized chains generate synchronized trajectories $\{X_t\}$ and $\{\widehat X_t\}$ by iterating the native reverse transition of Eq.~\eqref{eq:native_update}, with conditional marginals $\rho_t^\theta$ and $\widehat\rho_t^\Theta$. Define the synchronized drift $\delta_t$, the reference-state one-step error $\eta_t$, and the conditional distribution distance $d_t$ between the two chains
\begin{equation}
  \begin{aligned}
  \delta_t^2&=\mathbb E\bigl[\|\widehat X_t-X_t\|_t^2\bigr],\\
  \eta_t^2&=\mathbb E_C\,
  \mathbb E_{X_t\sim\rho_t^\theta(\cdot\mid C)}
  [\,r_t(X_t,C;\Theta)\,],\\
  d_t^2&=\mathbb E_C\,\bigl[
  W_{2,t}^2\bigl(\rho_t^\theta(\cdot\mid C),
  \widehat\rho_t^\Theta(\cdot\mid C)\bigr)\bigr].
  \end{aligned}
  \label{eq:coupled_drift_and_local_risk}
\end{equation}
The synchronized trajectories form a valid conditional coupling, so $d_t\le\delta_t$, and $\delta_T=0$ at the shared initial state. Since reverse sampling ends at $t=0$, $\delta_0$ measures the state discrepancy after the complete reverse process and controls the terminal conditional distribution distance $d_0$.

\begin{theorem}\label{thm:finite_horizon_stability}
Let $Y_{t-1}^\Theta=\Phi_t(X_t,C,\widehat{\mathcal D}_\Theta(X_t,C,t),\zeta_t)$ denote the quantized update applied to the full-precision current state, and suppose the propagated drift components $\chi_t^2=\mathbb E\|\widehat X_{t-1}-Y_{t-1}^\Theta\|_{t-1}^2$ satisfy $\chi_t\le L_t\,\delta_t$ for $t=1,\dots,T$ with finite deterministic $L_t\ge0$. Then, with $a_1=1$ and $a_t=\prod_{s=1}^{t-1}L_s$,
\begin{equation}
  \delta_{t-1}\le\eta_t+L_t\delta_t,
  \label{eq:stability_recursion}
\end{equation}
and
\begin{equation}
  d_0\le\delta_0
  \le\sum_{t=1}^{T}a_t\eta_t
  \le\Bigl(\sum_{t=1}^{T}\frac{a_t^2}{\omega_t}\Bigr)^{1/2}
  \mathcal R_{\mathrm{tr}}(\Theta)^{1/2}.
  \label{eq:terminal_bound}
\end{equation}
\end{theorem}
\begin{proof}
Write
\[
  \widehat X_{t-1}-X_{t-1}
  =\underbrace{(\widehat X_{t-1}-Y_{t-1}^{\Theta})}_{p_t}
   +\underbrace{(Y_{t-1}^{\Theta}-X_{t-1})}_{j_t}.
\]
Given $(X_t,C)$, $j_t$ equals $V_t-U_t$ in Eq.~\eqref{eq:synchronous_states} with $\zeta=\zeta_t$. By Eq.~\eqref{eq:local_transition_risk} and the law of total expectation,
\begin{align*}
  \mathbb E[\|j_t\|_{t-1}^2\mid X_t,C]&=r_t(X_t,C;\Theta),\\
  \mathbb E\|j_t\|_{t-1}^2&=\mathbb E\,r_t(X_t,C;\Theta)=\eta_t^2.
\end{align*}
By Minkowski's inequality and the hypothesis $\chi_t\le L_t\delta_t$,
\begin{align*}
  \delta_{t-1}&=\bigl(\mathbb E\|p_t+j_t\|_{t-1}^2\bigr)^{1/2}\\
  &\le \bigl(\mathbb E\|p_t\|_{t-1}^2\bigr)^{1/2}
      +\bigl(\mathbb E\|j_t\|_{t-1}^2\bigr)^{1/2}\\
  &=\chi_t+\eta_t\le L_t\delta_t+\eta_t.
\end{align*}
With $a_{T+1}=\prod_{s=1}^T L_s$, we have $a_{t+1}=a_tL_t$ for $1\le t\le T$. Multiplying the recurrence by $a_t\ge0$ gives $a_t\delta_{t-1}-a_{t+1}\delta_t\le a_t\eta_t$. Summing over $t$ and using $a_1=1$ and $\delta_T=0$ yields
\[
  \begin{aligned}
    \delta_0&=a_1\delta_0-a_{T+1}\delta_T\\
      &=\sum_{t=1}^T(a_t\delta_{t-1}-a_{t+1}\delta_t)
       \le\sum_{t=1}^T a_t\eta_t.
  \end{aligned}
\]
The joint law of $(X_0,\widehat X_0)$ given $C$ couples the terminal marginals, so $d_0\le\delta_0$. Since $\omega_t>0$, Cauchy--Schwarz gives
\begin{align*}
  \sum_{t=1}^T a_t\eta_t
    &=\sum_{t=1}^T \frac{a_t}{\sqrt{\omega_t}}\,(\sqrt{\omega_t}\,\eta_t)\\
    &\le\Bigl(\sum_{t=1}^T a_t^2/\omega_t\Bigr)^{1/2}
\Bigl(\sum_{t=1}^T\omega_t\eta_t^2\Bigr)^{1/2}.
\end{align*}
By Eqs.~\eqref{eq:population_transition_risk} and~\eqref{eq:coupled_drift_and_local_risk}, $\sum_{t=1}^T\omega_t\eta_t^2=\mathcal R_{\mathrm{tr}}(\Theta)$, which gives Eq.~\eqref{eq:terminal_bound}.
\end{proof}
\section{W2A2 Extreme-Low-Bit Stress Test}
\label{app:w2a2_extreme_low_bit}
\begin{table}[t]
  \centering
  \renewcommand{\arraystretch}{0.96}
  \setlength{\tabcolsep}{4pt}
  \caption{W2A2 stress test on AID. Each backbone is evaluated at FP32 and with \method{} at W4A4 and W2A2}
  \label{tab:w2a2_extreme_low_bit}
  \begin{tabular*}{0.95\linewidth}{@{\extracolsep{\fill}}llrrr@{}}
    \toprule
    \thead{Backbone} & \thead{Precision} & \thead{PSNR$\uparrow$} & \thead{SSIM$\uparrow$} & \thead{LPIPS$\downarrow$} \\
    \midrule
    EDiffSR
    & FP32 & 27.8228 & 0.7210 & 0.2984 \\
    \cmidrule(lr){2-5}
    & W4A4 & 27.8563 & 0.7223 & 0.2771 \\
    & W2A2 & 26.9640 & 0.6713 & 0.3806 \\
    \midrule
    FastDiffSR
    & FP32 & 28.0808 & 0.7431 & 0.2521 \\
    \cmidrule(lr){2-5}
    & W4A4 & 28.0775 & 0.7406 & 0.2534 \\
    & W2A2 & 26.7152 & 0.6650 & 0.3692 \\
    \midrule
    E$^2$DiffSR
    & FP32 & 27.8937 & 0.7211 & 0.1786 \\
    \cmidrule(lr){2-5}
    & W4A4 & 27.8713 & 0.7197 & 0.1793 \\
    & W2A2 & 26.0523 & 0.6536 & 0.2336 \\
    \bottomrule
  \end{tabular*}
\end{table}
We further quantize all eligible weights and activations of EDiffSR, FastDiffSR, and E$^2$DiffSR to 2 bits simultaneously under the same calibration budget to examine the lower precision limit of transition reconstruction. Table~\ref{tab:w2a2_extreme_low_bit} compares FP32, W4A4, and W2A2 on AID. Under W2A2, \method{} achieves $26.9640$, $26.7152$, and $26.0523$~dB PSNR on EDiffSR, FastDiffSR, and E$^2$DiffSR, respectively, corresponding to drops of $0.89$, $1.36$, and $1.82$~dB compared to W4A4, with expected SSIM decreases and LPIPS increases. Two trends stand out. First, the 2-bit degradation orders monotonically with step granularity and state-space compression, remaining smallest on EDiffSR, moderate on FastDiffSR, and largest on 4-step latent E$^2$DiffSR, where each large latent step leaves less redundancy for 4-level quantization. Second, even at 2 bits, \method{} avoids severe breakdown and surpasses multiple W4A4 local-reconstruction baselines from Table~\ref{tab:w4a4_three_backbone_quality}, including Q-Diffusion at $25.9538$, $23.2308$, and $15.2309$~dB on the three backbones, DMQ at $22.3621$ and $17.9570$~dB on FastDiffSR and E$^2$DiffSR, and PTQ4DM at $26.0968$ and $19.4321$~dB on EDiffSR and E$^2$DiffSR.
\section{Multi-Precision Results}
\label{app:multi_precision_results}
\begin{table*}[t]
  \centering
  \tablebodyfont
  \renewcommand{\arraystretch}{1.22}
  \setlength{\tabcolsep}{3pt}
  \caption{Restoration quality on AID at five weight and activation precisions. Bold and underlining mark the best and second-best quantized results for each precision and backbone. Ties share the same marking}
  \label{tab:backbones_aid_five_precision}
  \begin{tabular*}{0.95\linewidth}{@{\extracolsep{\fill}}llrrrrrrrrr@{}}
    \toprule
    \multicolumn{2}{c}{Setting} & \multicolumn{3}{c}{EDiffSR} & \multicolumn{3}{c}{FastDiffSR} & \multicolumn{3}{c}{E$^2$DiffSR} \\
    \cmidrule(lr){1-2}\cmidrule(lr){3-5}\cmidrule(lr){6-8}\cmidrule(lr){9-11}
    \thead{Precision} & \thead{Method} & \thead{PSNR$\uparrow$} & \thead{SSIM$\uparrow$} & \thead{LPIPS$\downarrow$} & \thead{PSNR$\uparrow$} & \thead{SSIM$\uparrow$} & \thead{LPIPS$\downarrow$} & \thead{PSNR$\uparrow$} & \thead{SSIM$\uparrow$} & \thead{LPIPS$\downarrow$} \\
    \midrule
    FP32 & --- & 27.8228 & 0.7210 & 0.2984 & 28.0808 & 0.7431 & 0.2521 & 27.8937 & 0.7211 & 0.1786 \\
    \midrule
    W8A8 & Q-Diffusion & 26.8846 & 0.6404 & 0.3245 & 27.5064 & 0.7285 & 0.2551 & 23.7707 & 0.5857 & 0.3556 \\
    & TFMQ-DM & \underline{27.6358} & 0.7087 & 0.3046 & 28.1044 & 0.7396 & \underline{0.2536} & 27.8924 & 0.7210 & \textbf{0.1785} \\
    & PTQ4DM & 27.1579 & 0.6657 & 0.3237 & 28.0521 & 0.7390 & 0.2577 & \textbf{27.9226} & \textbf{0.7225} & 0.1805 \\
    & TCAQ-DM & 27.4229 & 0.6972 & \underline{0.2900} & \textbf{28.1718} & \underline{0.7439} & 0.2597 & \underline{27.8990} & \underline{0.7214} & 0.1791 \\
    & DMQ & 27.6047 & \underline{0.7099} & \textbf{0.2751} & 28.1127 & 0.7410 & \textbf{0.2508} & 27.8922 & 0.7210 & \textbf{0.1785} \\
    & \method{} & \textbf{27.8081} & \textbf{0.7209} & 0.2912 & \underline{28.1712} & \textbf{0.7456} & 0.2566 & 27.8932 & 0.7211 & \underline{0.1786} \\
    \addlinespace[4pt]
    W6A8 & Q-Diffusion & 26.7721 & 0.6342 & 0.3360 & 27.5559 & 0.7302 & 0.2571 & 23.7955 & 0.5865 & 0.3549 \\
    & TFMQ-DM & 27.6235 & 0.7089 & 0.3034 & 28.1314 & 0.7401 & \underline{0.2558} & 27.8913 & 0.7210 & \textbf{0.1785} \\
    & PTQ4DM & 27.1268 & 0.6657 & 0.3165 & 28.0716 & 0.7393 & 0.2591 & \textbf{27.9202} & \textbf{0.7224} & 0.1804 \\
    & TCAQ-DM & \underline{27.7691} & \underline{0.7168} & 0.3097 & \underline{28.2156} & \underline{0.7455} & 0.2629 & \underline{27.8967} & \underline{0.7212} & 0.1790 \\
    & DMQ & 27.5818 & 0.7099 & \textbf{0.2850} & 28.1184 & 0.7406 & \textbf{0.2506} & 27.8931 & 0.7211 & \underline{0.1786} \\
    & \method{} & \textbf{27.8082} & \textbf{0.7211} & \underline{0.2955} & \textbf{28.2294} & \textbf{0.7465} & 0.2584 & 27.8930 & 0.7211 & 0.1787 \\
    \addlinespace[4pt]
    W4A8 & Q-Diffusion & 26.4069 & 0.6369 & 0.3262 & 27.5652 & 0.7281 & \textbf{0.2475} & 23.7967 & 0.5847 & 0.3603 \\
    & TFMQ-DM & 26.7420 & 0.6939 & \underline{0.2832} & 28.1543 & 0.7405 & 0.2721 & 27.8826 & 0.7205 & \textbf{0.1782} \\
    & PTQ4DM & 26.7628 & 0.6563 & 0.3071 & 28.1407 & 0.7429 & 0.2760 & \textbf{27.9100} & \textbf{0.7219} & 0.1805 \\
    & TCAQ-DM & \underline{27.7158} & \textbf{0.7193} & 0.3093 & 28.1305 & 0.7405 & 0.2678 & \underline{27.8961} & \underline{0.7212} & 0.1792 \\
    & DMQ & 27.2651 & 0.6851 & \textbf{0.2732} & \underline{28.2418} & \underline{0.7431} & \underline{0.2646} & 27.8899 & 0.7208 & \underline{0.1785} \\
    & \method{} & \textbf{27.7970} & \underline{0.7187} & 0.2864 & \textbf{28.3291} & \textbf{0.7463} & 0.2928 & 27.8869 & 0.7207 & 0.1791 \\
    \addlinespace[4pt]
    W4A6 & Q-Diffusion & 26.0105 & 0.6061 & 0.3359 & 27.5019 & 0.7027 & \textbf{0.2580} & 19.3212 & 0.4374 & 0.5768 \\
    & TFMQ-DM & 26.6011 & 0.6776 & \textbf{0.2681} & 27.6713 & 0.7128 & 0.2813 & 27.8603 & 0.7194 & 0.1773 \\
    & PTQ4DM & 26.3717 & 0.6323 & 0.3190 & 27.8790 & \underline{0.7297} & 0.2836 & 27.7699 & 0.7164 & \textbf{0.1739} \\
    & TCAQ-DM & \underline{27.5876} & \underline{0.7095} & 0.3169 & 27.7658 & 0.7216 & 0.2721 & 27.8224 & 0.7179 & \underline{0.1754} \\
    & DMQ & 26.9823 & 0.6656 & \underline{0.2762} & \underline{28.0028} & 0.7291 & \underline{0.2709} & \underline{27.8692} & \underline{0.7198} & 0.1777 \\
    & \method{} & \textbf{27.8429} & \textbf{0.7214} & 0.2794 & \textbf{28.2186} & \textbf{0.7415} & 0.2899 & \textbf{27.8906} & \textbf{0.7208} & 0.1791 \\
    \addlinespace[4pt]
    W4A4 & Q-Diffusion & 25.9538 & 0.5743 & 0.4412 & 23.2308 & 0.3654 & 0.6248 & 15.2309 & 0.2942 & 0.7043 \\
    & TFMQ-DM & \underline{27.4952} & \underline{0.6970} & 0.2873 & 26.7199 & 0.6454 & 0.3497 & \underline{26.1518} & \underline{0.6596} & \underline{0.2266} \\
    & PTQ4DM & 26.0968 & 0.5781 & 0.3904 & \underline{27.4988} & \underline{0.7043} & 0.3092 & 19.4321 & 0.4160 & 0.5965 \\
    & TCAQ-DM & 27.4699 & 0.6925 & \underline{0.2870} & 27.1673 & 0.6800 & \underline{0.2997} & 24.2052 & 0.5903 & 0.3712 \\
    & DMQ & 26.9782 & 0.6547 & 0.3460 & 22.3621 & 0.3176 & 0.5993 & 17.9570 & 0.3323 & 0.6898 \\
    & \method{} & \textbf{27.8563} & \textbf{0.7223} & \textbf{0.2771} & \textbf{28.0775} & \textbf{0.7406} & \textbf{0.2534} & \textbf{27.8713} & \textbf{0.7197} & \textbf{0.1793} \\
    \bottomrule
  \end{tabular*}
\end{table*}
Table~\ref{tab:backbones_aid_five_precision} evaluates all six PTQ methods on AID across five bit-width settings from W8A8 down to W4A4. At W8A8, W6A8, and W4A8, activation quantization noise is small and most methods stay close to their FP32 references, with top scores separated by less than $0.1$--$0.3$~dB on FastDiffSR and E$^2$DiffSR. As activation precision drops from 6 bits to 4 bits, however, local-reconstruction methods suffer a large decline on the residual and latent backbones. Moving from W4A6 to W4A4, DMQ drops by $5.64$~dB on FastDiffSR and $9.91$~dB on E$^2$DiffSR, PTQ4DM drops by $8.34$~dB on E$^2$DiffSR, and Q-Diffusion falls by $4.27$ and $4.09$~dB on FastDiffSR and E$^2$DiffSR, respectively. By contrast, \method{} stays nearly stable over all five bit-width settings, remaining within $0.15$~dB of its W8A8 PSNR on the three backbones with W8A8-to-W4A4 changes of $+0.05$, $-0.09$, and $-0.02$~dB, and takes first place in PSNR, SSIM, and LPIPS at W4A4. This trend matches the W4A8-to-W4A4 behavior on Stable Diffusion v1.4 (Table~\ref{tab:sd_transfer}), showing that cross-site transition supervision is most beneficial at 4-bit activations.
\section{LoveDA Segmentation Examples}
\label{app:loveda_segmentation}
\begin{figure*}[p]
\centering
\includegraphics[width=0.95\textwidth]{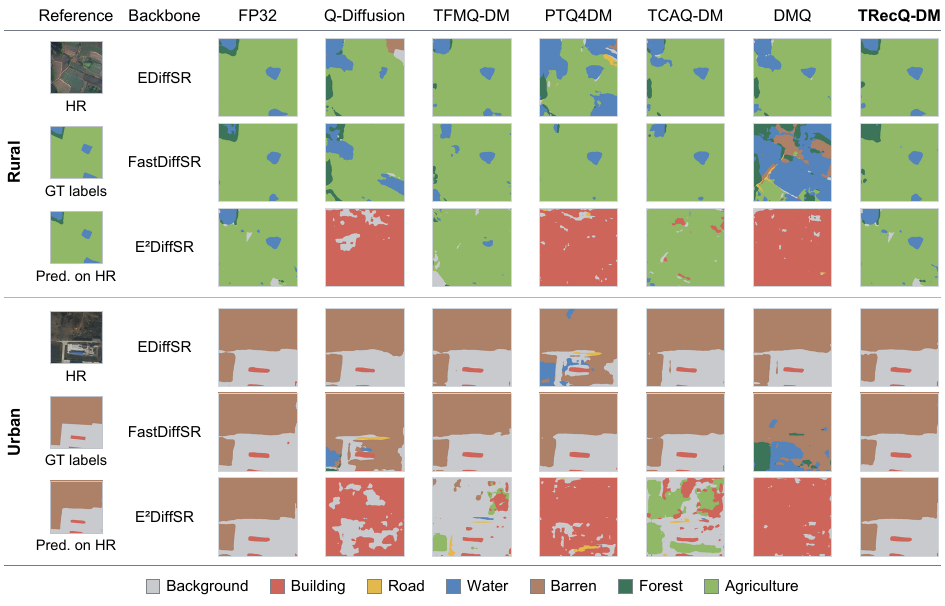}
\caption{PSPNet-R50 predictions on two LoveDA scenes for all methods in Table~\ref{tab:loveda_PSPNet-R50}. Each panel shows the HR image, ground-truth labels, and prediction on HR at the left}
\label{fig:loveda_masks}
\end{figure*}

\begin{figure*}[p]
\centering
\includegraphics[width=0.95\textwidth]{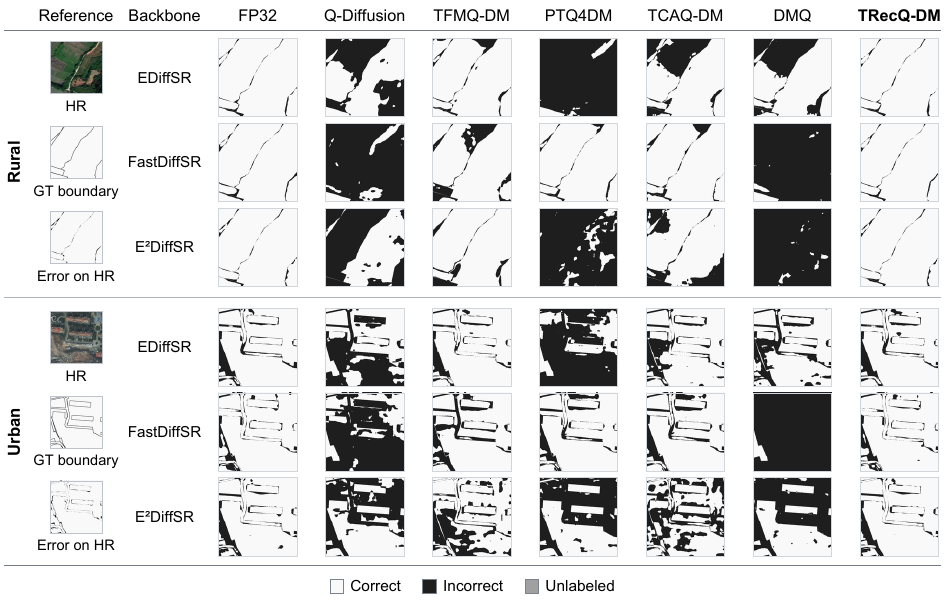}
\caption{PSPNet-R50 segmentation errors on two additional LoveDA scenes. The upper and lower groups show the rural and urban scenes, respectively. Black pixels mark incorrect labels}
\label{fig:loveda_errors}
\end{figure*}

Figure~\ref{fig:loveda_masks} visualizes the PSPNet-R50 semantic masks predicted from the W4A4 restorations reported in Table~\ref{tab:loveda_PSPNet-R50} on a rural farmland scene and an urban building scene. On E$^2$DiffSR, Q-Diffusion, PTQ4DM, and DMQ misclassify almost the entire rural and urban scenes as buildings, TFMQ-DM loses urban structures into background noise, and TCAQ-DM misclassifies large urban zones as agriculture. On FastDiffSR, DMQ similarly degrades into erratic water and forest patches, and on EDiffSR PTQ4DM introduces widespread false water labels on both scenes. \method{} matches the FP32 masks closely on all three backbones, preserving both the small central water pond in the rural scene and clear building footprints in the urban scene. Figure~\ref{fig:loveda_errors} shows the same trend in pixel-wise error maps on two additional scenes, where other baselines produce dense black error blocks and \method{} restricts errors largely to thin class boundaries, matching the FP32 and HR references.
\section{Additional Restoration and Generation Examples}
\label{app:restoration_generation}
\begin{figure*}[p]
\centering
\includegraphics[width=0.93\textwidth]{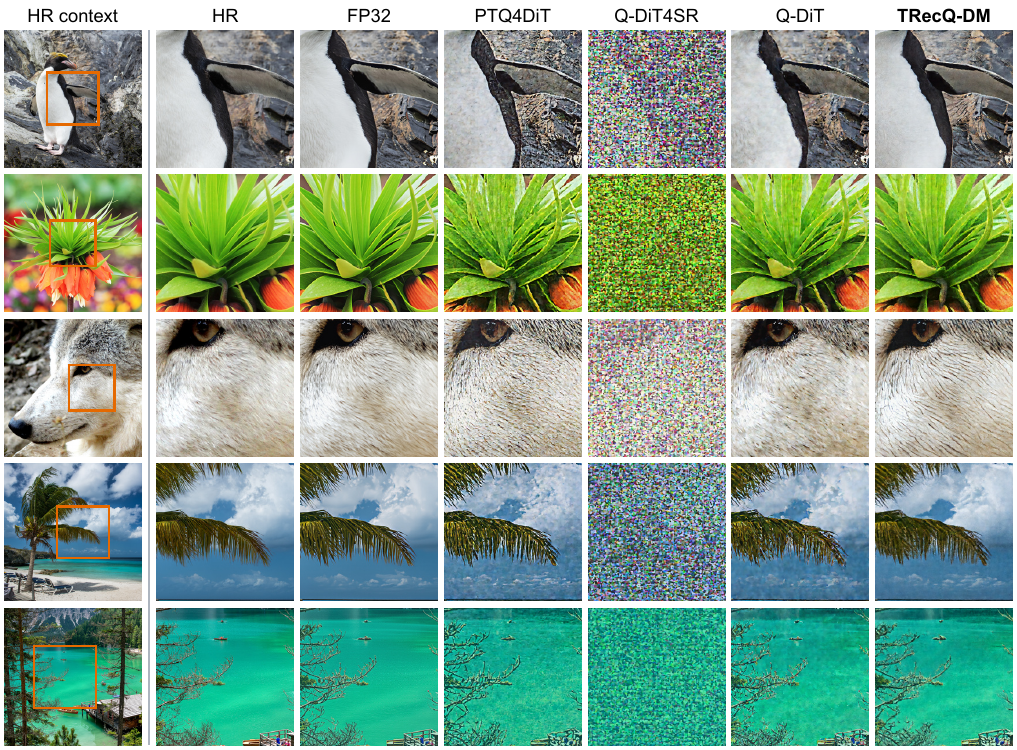}
\caption{Additional qualitative restorations from DiT4SR on DIV2K. The leftmost column shows the corresponding HR context with the orange box marking the evaluated region}
\label{fig:dit4sr_additional}
\end{figure*}

\begin{figure*}[p]
\centering
\includegraphics[width=0.93\textwidth]{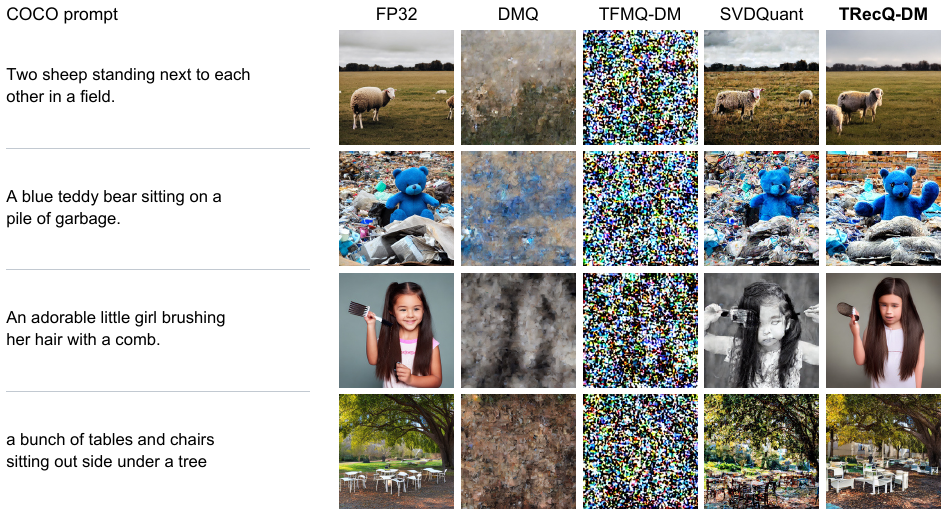}
\caption{FP32 and W4A4 generations from Stable Diffusion v1.4 for COCO prompts}
\label{fig:sd_generation}
\end{figure*}

Figure~\ref{fig:dit4sr_additional} shows five additional W4A4 DiT4SR restorations on DIV2K under matched inputs. Consistent with Fig.~\ref{fig:dit4sr_visual}, Q-DiT4SR degrades into dense color noise on all five scenes, PTQ4DiT adds granular mottling over smooth surfaces such as the penguin chest, clouds, and turquoise water while coarsening plant leaves and wolf fur, and Q-DiT leaves residual grain. \method{} stays closest to FP32 and HR, preserving smooth surfaces, fine fur strands, leaf veins, and foliage. Figure~\ref{fig:sd_generation} compares W4A4 Stable Diffusion v1.4 generations on four MS-COCO prompts under identical initial noise. TFMQ-DM outputs unstructured noise and DMQ produces blurry color patches on every prompt. SVDQuant keeps a coarse layout on three scenes but desaturates into monochrome with distorted facial and comb geometry on the portrait prompt. \method{} follows all four prompts closely, preserving clear scene layout and color tones on the outdoor examples as well as intact facial details in the portrait.
\clearpage
\backmatter

\section*{Statements and Declarations}
\begin{itemize}
\item \textbf{Funding} This work was supported by the National Key Research and Development Program of China (Grant No.~2024YFE0216800), the Jing-Jin-Ji Regional Integrated Environmental Improvement -- National Science and Technology Major Project (Grant No.~2026ZD1211102), the Natural Science Foundation of Heilongjiang Province (Grant No.~BS2026F002), and the National Natural Science Foundation of China (Grant No.~12171123).
\item \textbf{Competing Interests} The authors have no competing interests to declare that are relevant to the content of this article.
\item \textbf{Data Availability} All datasets used in this study are publicly available benchmarks, namely ImageNet~\citep{deng2009imagenet}, DIV2K~\citep{agustsson2017div2k}, AID~\citep{xia2017aid}, UCMerced~\citep{yang2010ucmerced}, LoveDA~\citep{wang2021loveda}, and MS-COCO~\citep{lin2014coco}, and can be accessed through the cited publications and their official repositories.
\item \textbf{Code Availability} The code of this paper will be available upon publication.
\item \textbf{Author Contributions} Zhouyi Qian led the conceptualization, methodology, experiments, and original draft. Yuanxun Xu assisted with data preparation, and Junqi Gao contributed to manuscript revision. Dazhi Zhang, Yao Li, and Zhichang Guo provided supervision and funding acquisition. All authors read and approved the final manuscript.
\end{itemize}

\setlength{\bibsep}{0.6em}
\bibliography{references}
\end{document}